\documentclass[10pt,twocolumn,letterpaper]{article}

\usepackage[pagenumbers]{cvpr} 

\usepackage[T1]{fontenc}

\usepackage{colortbl}
\usepackage{multirow}
\usepackage{array}
\usepackage{pifont}
\usepackage{algorithm}
\usepackage{algpseudocode}

\newcommand{\bench}{RiverBio\xspace}
\newcommand{\method}{EcoWitness\xspace}

\definecolor{grpA}{HTML}{2F6DB5}
\definecolor{grpB}{HTML}{16A37B}
\definecolor{grpC}{HTML}{D98A2B}
\definecolor{grpD}{HTML}{7B5CC4}
\definecolor{grpE}{HTML}{7A9A2E}
\definecolor{grpF}{HTML}{C94F7C}
\definecolor{heat}{HTML}{16A37B}      
\definecolor{ours}{HTML}{E3F4EE}      
\definecolor{gain}{HTML}{0E7C5B}      
\definecolor{rulegray}{HTML}{8A8F98}
\definecolor{headgray}{HTML}{F1F3F5}

\newcommand{\grp}[2]{{\setlength{\fboxsep}{1.2pt}\colorbox{grp#1}{\textcolor{white}{\textbf{\textsf{#2}}}}}}
\newcommand{\hc}[2]{\cellcolor{heat!#1}#2}
\newcommand{\rh}[1]{\multicolumn{1}{c}{\rlap{\rotatebox{55}{#1}}}}
\newcommand{\best}[1]{\textbf{#1}}

\newcommand{\up}{$\uparrow$}
\newcommand{\down}{$\downarrow$}
\newcommand{\cmark}{\textcolor{gain}{\ding{51}}}
\newcommand{\xmark}{\textcolor{rulegray}{\ding{55}}}

\renewcommand{\floatpagefraction}{0.90}
\renewcommand{\dblfloatpagefraction}{0.90}
\usepackage{tikz}
\usepackage{tcolorbox}

\definecolor{cvprblue}{rgb}{0.21,0.49,0.74}
\usepackage[pagebackref,breaklinks,colorlinks,allcolors=cvprblue]{hyperref}

\def\confName{CVPR}
\def\confYear{2027}

\title{RiverBio: Benchmark for Biodiversity Understanding and Ecological Reasoning}

\author{Yanlong Chen \and Yining Chen \and Yichen Guo \and Qi Wang \and Xiaowei Zhang \and Yawei Li \and Song Zhang}

\definecolor{fpDeep}{HTML}{0B2E38}  
\definecolor{fpTeal}{HTML}{2E6468}  
\definecolor{fpMist}{HTML}{7FA6A5}  
\definecolor{fpSand}{HTML}{CDBFA3}  
\hypersetup{
  pdftitle={RiverBio: Benchmark for Biodiversity Understanding and Ecological Reasoning},
  pdfauthor={Yanlong Chen, Yining Chen, Yichen Guo, Qi Wang, Xiaowei Zhang, Yawei Li, Song Zhang}
}

\newcommand{\fpinvisible}[1]{\ifdefined\pdfliteral\pdfliteral direct{3 Tr}#1\pdfliteral direct{0 Tr}\fi}
\newcommand{\fpaff}[1]{\textsuperscript{\normalfont\color{fpTeal}#1}}
\newcommand{\fplogo}[1]{\raisebox{\dimexpr-0.5\height+0.6ex\relax}{#1}\hspace{0.4em}}
\newcommand{\fprule}{%
  \begin{tikzpicture}
    \foreach \c/\a/\b in {fpDeep/0/0.245, fpTeal/0.255/0.495, fpMist/0.505/0.745, fpSand/0.755/1}
      \fill[\c, rounded corners=0.9pt] (\a*\linewidth,0) rectangle (\b*\linewidth,1.8pt);
  \end{tikzpicture}}

\makeatletter
\def\@maketitle{%
  \newpage
  \null
  \begin{tikzpicture}[remember picture, overlay]
    \shade[left color=fpDeep, middle color=fpTeal, right color=fpSand]
      (current page.north west) rectangle ([yshift=-9pt]current page.north east);
  \end{tikzpicture}%
  \par\kern -0.34in 
  \begin{center}
    {\makebox[0pt][l]{\fpinvisible{RiverBio:}}%
      \includegraphics[height=1.75cm]{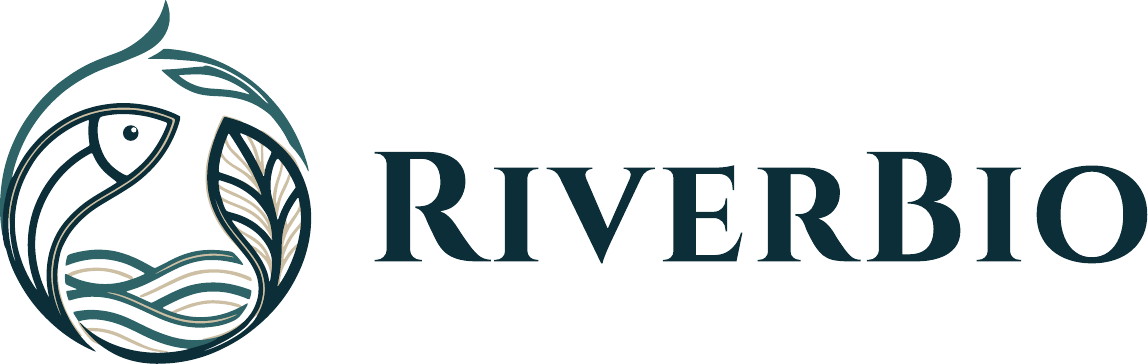}\par}
    \vskip 0.09in
    {\sffamily\bfseries\fontsize{13.5}{16.5}\selectfont\color{fpTeal}%
      Benchmark for Biodiversity Understanding and Ecological Reasoning\par}
    \vskip 0.11in
    \fprule\par
    \vskip 0.12in
    {\large\bfseries
      Yanlong Chen\fpaff{1}\hspace{1.1em}Yining Chen\fpaff{2}\hspace{1.1em}%
      Yichen Guo\fpaff{1}\hspace{1.1em}Qi Wang\fpaff{3}\\[3pt]
      Xiaowei Zhang\fpaff{4}\hspace{1.1em}Yawei Li\fpaff{1}\hspace{1.1em}Song Zhang\fpaff{4}\par}
    \vskip 0.11in
    {\normalsize\color{fpDeep}%
      \mbox{\fplogo{\includegraphics[height=0.62cm]{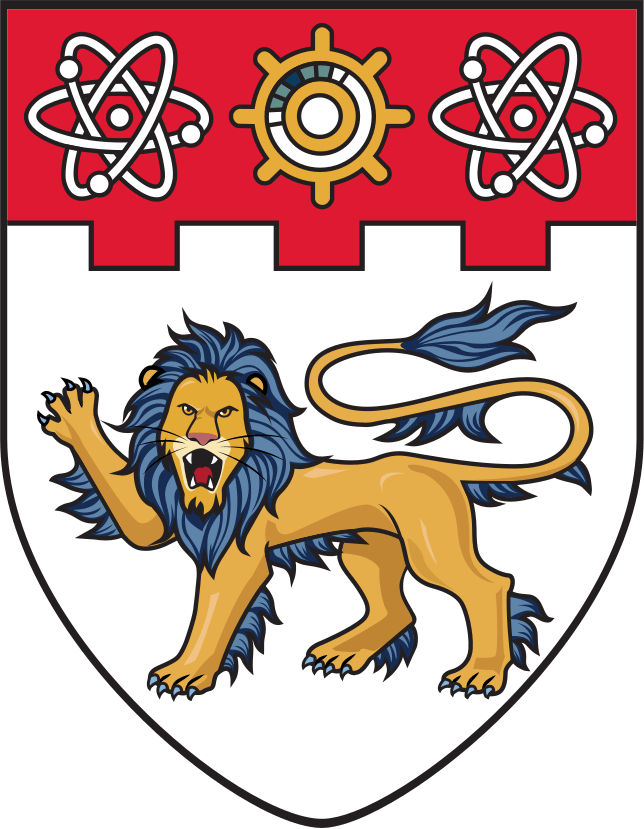}}%
        \fpaff{1}Nanyang Technological University}\hspace{1.5em}%
      \mbox{\fplogo{\includegraphics[height=0.62cm]{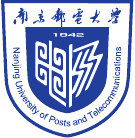}}%
        \fpaff{2}Nanjing University of Posts and Telecommunications}\\[5pt]
      \mbox{\fplogo{\includegraphics[height=0.62cm]{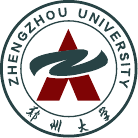}}%
        \fpaff{3}Zhengzhou University}\hspace{1.5em}%
      \mbox{\fplogo{\includegraphics[height=0.62cm]{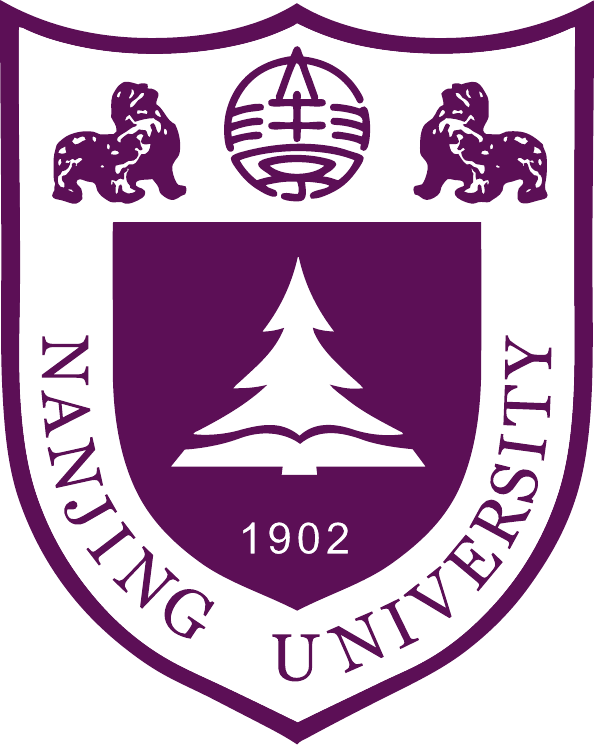}}%
        \fpaff{4}Nanjing University}\par}
    \vskip 0.16in
  \end{center}}

\def\abstract{%
  \centerline{\tcbox[on line, arc=7pt, boxrule=0pt, colback=fpDeep, colframe=fpDeep,
      boxsep=0pt, left=9pt, right=9pt, top=2.4pt, bottom=2.4pt]{%
      \color{white}\sffamily\bfseries\footnotesize ABSTRACT}}%
  \vspace*{1pt}\noindent\itshape\ignorespaces}

\makeatother

\begin{document}
\twocolumn[{%
\renewcommand\twocolumn[1][]{#1}%
\maketitle
\begin{center}
  \centering
  \captionsetup{type=figure}
  \vspace{-1.2em}
  \includegraphics[width=\textwidth]{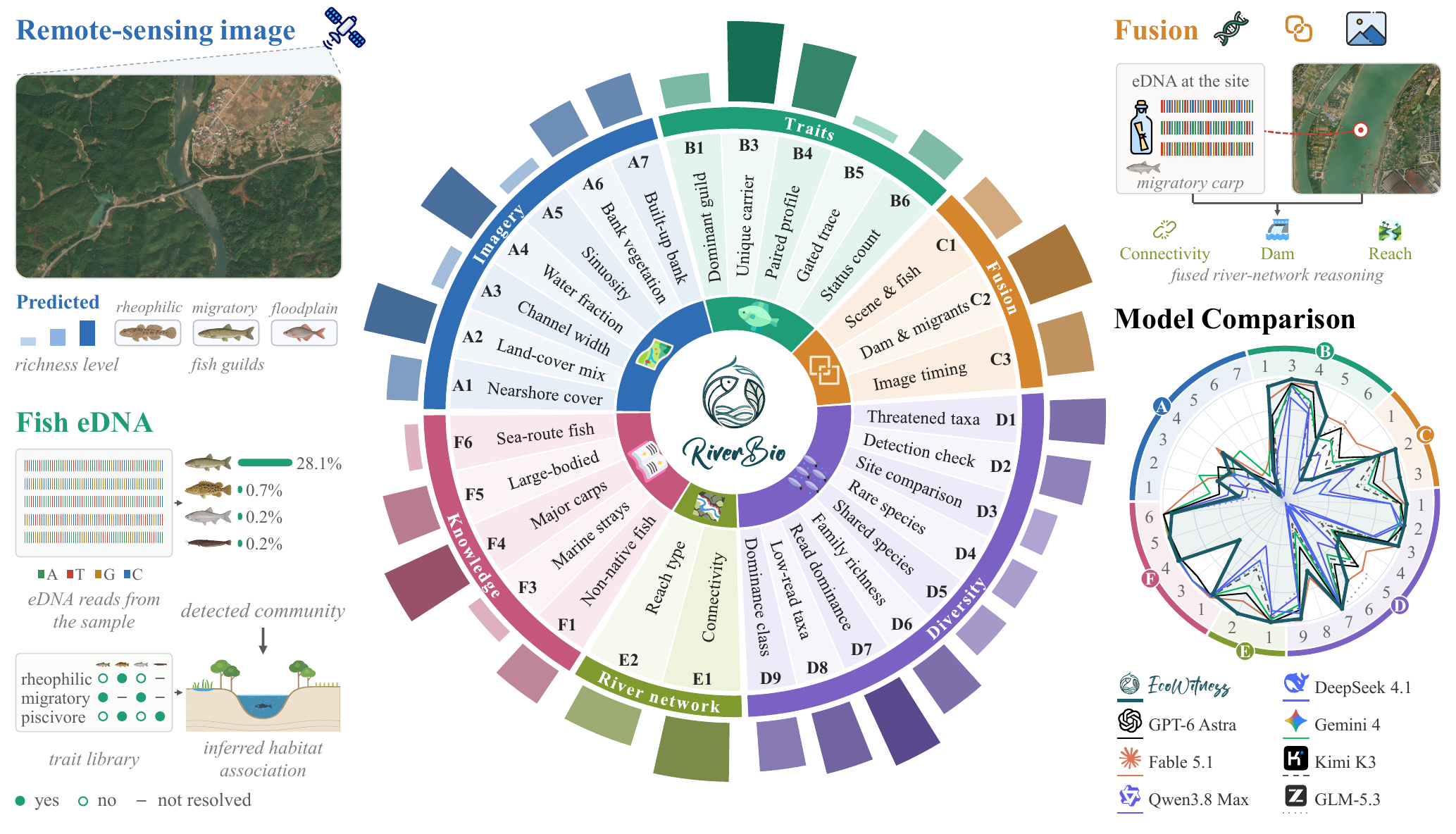}
  \vspace{-1.4em}
\captionof{figure}{\textbf{\bench at a glance.} Each river site contributes a Sentinel-2 image and the fish community with read abundances detected by environmental DNA, linked to a trait library for habitat association (left). 31 question families in six task groups are answered by executable rules over this evidence (centre), with outer radial bars indicating the question count per family. Fusion questions tie detected communities to connectivity, dam, and reach records (top right). The radar chart (bottom right) compares the per-family accuracy of eight models on the test split, where \method brings an open 9B model to the level of the strongest proprietary systems.}
  \label{fig:teaser}
\end{center}%
}]

\begin{abstract}
Ecological reasoning requires synthesizing habitat imagery with species observations and revising conclusions when evidence shifts. Yet static benchmarks cannot tell whether a multimodal model reasons from supplied evidence or recalls species priors. We introduce \bench, a counterfactual benchmark built from 3{,}267 fish environmental DNA samples across 1{,}300 Chinese river sites, paired with Sentinel-2 imagery and river-network records. Spanning 50{,}271 four-option questions across 31 families and six task groups, every instance pairs an explicit input specification with an executable rule over itemized witnesses. An independent engine verifies reference answers, extracts supporting and load-bearing evidence sets, and recomputes ground truth under controlled edits to species identity, traits, read abundance, conservation status, imagery, and river records, yielding 381K records across spatially disjoint splits. \bench exposes a stark gap between answering and evidence following: DeepSeek 4.1, scoring 76.6\% on static questions, adapts to just 49.7\% of silently edited, answer-changing cases. Turning this verification engine into a judge-free reward function, we propose \method, a reinforcement learning framework with ecologically graded credit. Updating only 0.91\% of an open 9B model's parameters, \method boosts accuracy from 62.1\% to 90.9\%, matching top reasoning models without reasoning traces, while raising answer-changing silent-edit accuracy from 35.9\% to 89.0\% and attribution faithfulness to 95.3\%.
\end{abstract}
\section{Introduction}
\label{sec:intro}

Rivers hold a disproportionate share of the planet's biodiversity yet are losing it rapidly~\cite{reid2019emerging}, with only 37\% of rivers longer than 1{,}000\,km remaining free-flowing~\cite{grill2019mapping}.
Two observation systems now characterize river reaches at scale: satellite imagery captures channel morphology, riparian vegetation and land use~\cite{drusch2012sentinel}, while environmental DNA (eDNA) metabarcoding recovers resident fish communities from water samples~\cite{deiner2017environmental}.
An ecological assessment reads the two together and is never final: a detection is withdrawn after quality control, a sequence is reassigned to a sister species, a clear image replaces a hazy one.
Each update either overturns the conclusion or leaves it intact, so a reliable assessor must know exactly which evidence the conclusion rests on.
We ask the same of multimodal large language models (MLLMs)~\cite{liu2023visual,bai2025qwen3}: answer from the evidence supplied, name the items the answer rests on, and revise exactly when those items change.
General~\cite{liu2024mmbench,yue2024mmmu}, biodiversity~\cite{maruf2024vlm4bio,vendrow2024inquire} and remote-sensing benchmarks~\cite{lobry2020rsvqa,li2024vrsbench,danish2025geobench} score one answer on one fixed input, so a correct prediction cannot be attributed to reading the evidence rather than recalling a prior about the species.

We introduce \bench (\cref{fig:teaser}), a benchmark in which the link between evidence and conclusion is exact.
It is built on field data of rare scale and ecological breadth: 3{,}267 fish eDNA samples from 23 campaigns at 1{,}300 sites across six major river basins of China between 2020 and 2024, filtered in triplicate and resolved by 12S metabarcoding into 578 fish taxa, from IUCN-threatened to alien species, each linked to a 17-field trait library.
Every sample is paired with a co-located Sentinel-2 image and with river-network records of the same reach, so the questions concern real communities, real habitats and real pressures.
Its 50{,}271 four-option questions span 31 families in six task groups, and every family is an executable rule over individually identified evidence items.
For any state of the evidence, an independent rule engine computes the reference answer, the items that support it, and the load-bearing items whose removal alone would change it.
Editing species identity, ecological traits, read abundance, conservation status, imagery and river records, through silent edits, announced revisions and multi-step chains, yields 381K records with exact ground truth on spatially disjoint splits.
\bench thus measures whether a model holds its answer when redundant evidence shifts, moves it when necessary evidence changes, and relies on the witnesses it cites.

An engine that scores any reply exactly is also a reward function.
We propose \method, verifier-guided reinforcement learning that samples several replies per episode, scores them by rule with ecologically graded credit, and reinforces those that beat their group mean, with no reference reasoning and no judge model.
Evaluating seven frontier API MLLMs and an open 9B model on \bench yields two findings.
\emph{First, static accuracy conceals how answers are reached}: DeepSeek 4.1 answers 76.6\% of the questions yet reaches the new answer on 49.7\% of silently edited, answer-changing evidence, and GLM-5.3 with reasoning enabled answers 85.5\% and still leaves a quarter of such edits unfollowed.
\emph{Second, verifier-guided learning closes the scale gap}: updating 0.91\% of the parameters of Qwen3.5-9B, \method raises accuracy from 62.1\% to 90.9\%, surpassing Gemini 4 and GPT-6 Astra with reasoning enabled while replying directly, and raises adaptation to answer-changing silent edits from 35.9\% to 89.0\% and attribution faithfulness from 61.9\% to 95.3\%.

Our contributions are summarized as follows:
\begin{itemize}
  \item \textbf{\bench}, the first multimodal benchmark that pairs field eDNA with co-located satellite imagery and river-network records, spanning six river basins and 578 fish taxa in 50{,}271 rule-verified questions across 31 families on spatially disjoint splits.
  \item \textbf{A witness protocol with counterfactual revisions}: 381K records with exact answers and evidence sets under ecologically grounded edits, with metrics that separate following the evidence from recalling an answer.
  \item \textbf{\method}, a judge-free, verifier-guided reinforcement learning method with ecologically graded rewards, which lifts an open 9B model to frontier API accuracy (90.9\%) and to 89.0\% adaptation on answer-changing silent edits.
\end{itemize}

\begin{figure*}[t]
  \centering
  \includegraphics[width=0.60\textwidth]{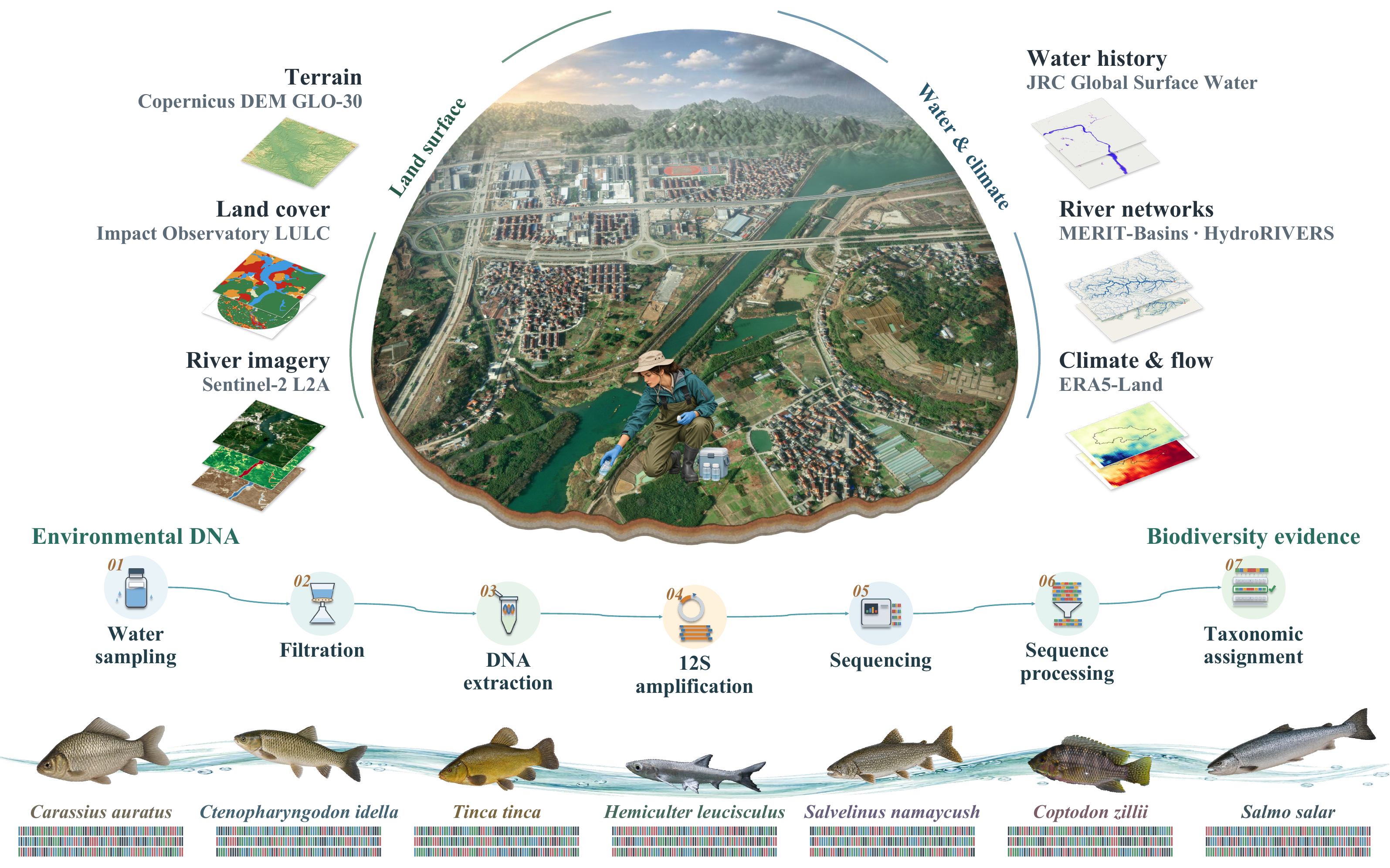}
  \caption{\textbf{Field evidence behind every question.} Each eDNA sample is matched to Sentinel-2 imagery and to land-cover, terrain, surface-water, river-network and climate layers of the sampled reach (top). 12S metabarcoding turns filtered river water into a list of detected fish species with read counts, which links to trait and conservation records (bottom).}
  \label{fig:sources}
\end{figure*}

\section{Related work}
\label{sec:related}

MMBench~\cite{liu2024mmbench} and MMMU~\cite{yue2024mmmu} assess general visual perception and knowledge.
In biodiversity, VLM4Bio~\cite{maruf2024vlm4bio} and INQUIRE~\cite{vendrow2024inquire} query organism photographs, BioCLIP~\cite{stevens2024bioclip} learns species representations, SatBird~\cite{teng2023satbird} and TaxaBind~\cite{sastry2025taxabind} link species to satellite views, and BIOSCAN-5M~\cite{gharaee2024bioscan} pairs insect images with DNA barcodes.
Closest to our setting, multimodal deep learning predicts river fish biodiversity from eDNA and satellite imagery~\cite{zhang2026spatiotemporal}.
Remote-sensing VLMs and benchmarks target visual understanding of Earth-observation imagery across spatial scales~\cite{lobry2020rsvqa,li2024vrsbench,danish2025geobench,zhang2026beyond}.
\bench turns paired evidence into questions with rule-computed answers (\cref{tab:compare}).

CLEVR~\cite{johnson2017clevr} generates questions from functional programs, and VQA~v2~\cite{goyal2017making} balances answers against language priors.
Contrast sets~\cite{gardner2020evaluating} and counterfactual data~\cite{kaushik2019learning,chen2020counterfactual} perturb inputs to examine decision boundaries.
ERASER~\cite{deyoung2020benchmark} scores rationales by evidence removal, citation benchmarks check generated attributions~\cite{gao2023enabling}, and a stated explanation need not reflect what drives a prediction~\cite{jacovi2020towards,turpin2023language}.
In \bench, the rule specifies the effect of every edit and the necessity of every item exactly, so stated attribution is tested against measured behaviour at scale.
These rules also provide rewards: policy-gradient training~\cite{williams1992simple} with self-critical~\cite{rennie2017self} or group-relative baselines~\cite{shao2024deepseekmath} optimises computed rewards, including for visual grounding~\cite{liu2025visual}, and \method extends these rewards from task outputs to the use of evidence, complementing distillation as a route to capable compact models~\cite{chen2026gated}.

\begin{table}[t]
  \centering
  \footnotesize
  \setlength{\tabcolsep}{2.4pt}
  \begin{tabular}{@{}llccccc@{\hspace{14pt}}}
    \toprule
    Benchmark & Evidence & \rh{eDNA} & \rh{Satellite} & \rh{Rule-computed} & \rh{Attribution} & \rh{Edits} \\
    \midrule
    MMMU~\cite{yue2024mmmu} & educational images & \xmark & \xmark & \xmark & \xmark & \xmark \\
    VLM4Bio~\cite{maruf2024vlm4bio} & organism photos & \xmark & \xmark & \xmark & \xmark & \xmark \\
    INQUIRE~\cite{vendrow2024inquire} & organism photos & \xmark & \xmark & \xmark & \xmark & \xmark \\
    RSVQA~\cite{lobry2020rsvqa} & satellite images & \xmark & \cmark & \cmark & \xmark & \xmark \\
    VRSBench~\cite{li2024vrsbench} & satellite images & \xmark & \cmark & \xmark & \xmark & \xmark \\
    GEOBench-VLM~\cite{danish2025geobench} & satellite images & \xmark & \cmark & \xmark & \xmark & \xmark \\
    CLEVR~\cite{johnson2017clevr} & synthetic scenes & \xmark & \xmark & \cmark & \xmark & \xmark \\
    ERASER~\cite{deyoung2020benchmark} & text documents & \xmark & \xmark & \xmark & \cmark & \xmark \\
    \rowcolor{ours}
    \textbf{\bench} & eDNA, image, records & \cmark & \cmark & \cmark & \cmark & \cmark \\
    \bottomrule
  \end{tabular}
  \caption{\textbf{Position of \bench.} \emph{Rule-computed}: reference answers follow from an executable rule. \emph{Attribution}: reference evidence sets accompany each answer. \emph{Edits}: evidence is edited and the reference recomputed.}
  \label{tab:compare}
\end{table}

\section{Data collection and processing}
\label{sec:data}

\subsection{Data collection}
\label{sec:collection}

We collected 3{,}267 eDNA samples in 23 campaigns between December 2020 and October 2024 across the Yangtze, Yellow, Huai, Hai, Pearl and southeastern river basins of China (\cref{fig:sources}).
The campaigns cover 1{,}300 sites, 858 of them sampled on two to eight dates.
At each sampling event three 1\,L surface-water replicates were filtered, and a 170\,bp fragment of the mitochondrial 12S rRNA gene was amplified with Tele02 primers~\cite{taberlet2018environmental} and sequenced on an Illumina MiSeq.
Reads were merged with VSEARCH~\cite{rognes2016vsearch}, clustered with SWARM~\cite{mahe2015swarm} and assigned with OBITools~\cite{boyer2016obitools} against NCBI fish sequences (\cref{sec:supp-edna}).

Each sample is paired with a co-located Sentinel-2 Level-2A scene~\cite{drusch2012sentinel}: a site-centred $256\times256$-pixel patch on a 10\,m grid ($2.56\times2.56$\,km), selected among candidate scenes by cloud and valid-pixel coverage, with a median of 8 days between acquisition and sampling.

\begin{figure*}[t]
  \centering
  \includegraphics[width=0.96\textwidth]{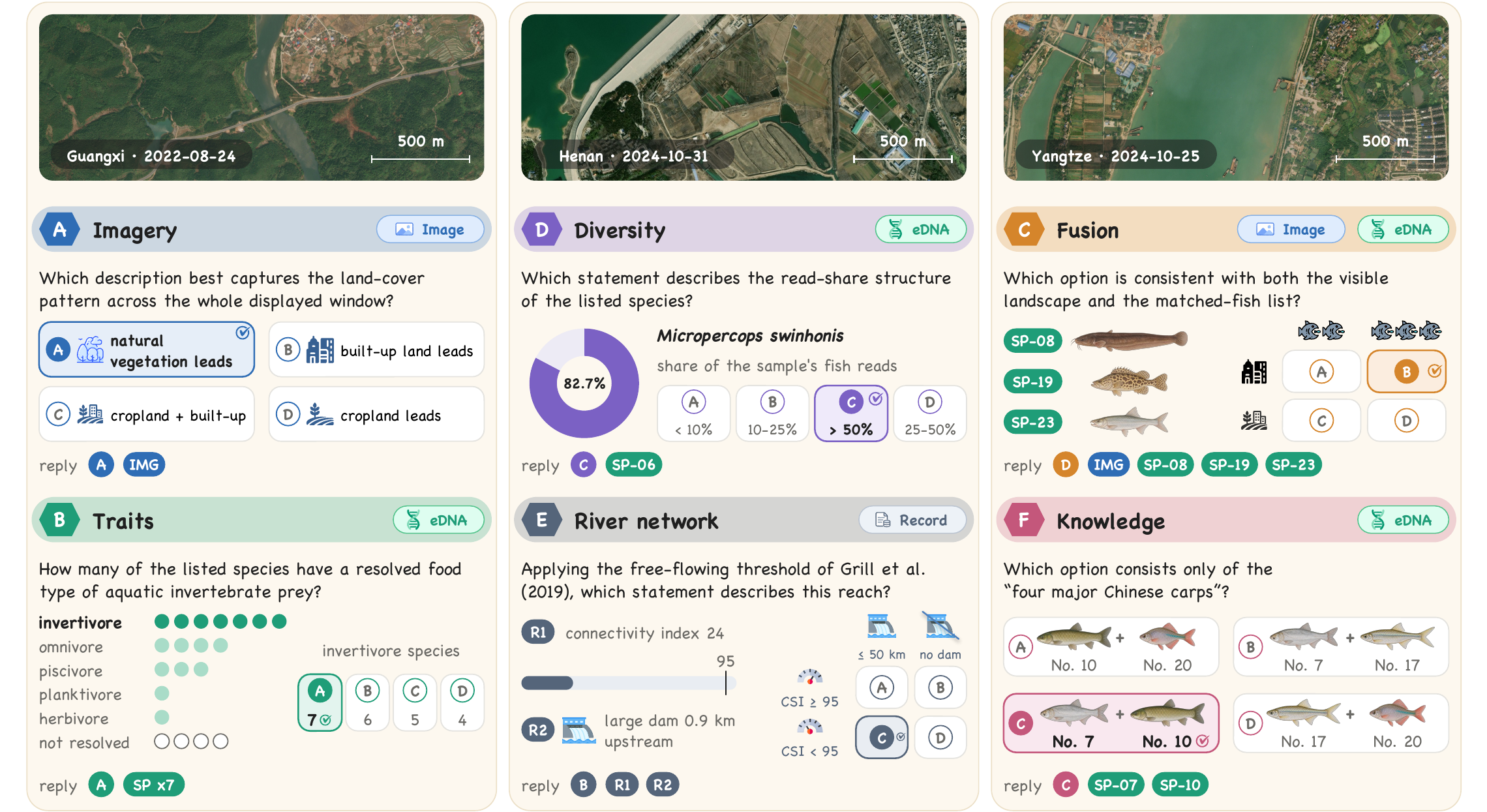}
\caption{\textbf{One question from each task group}, beneath high-resolution views of three sampled sites, with its reference reply in the witness protocol: the selected option (ticked), followed by the identifiers of the evidence it rests on (the image \texttt{IMG}, species cards \texttt{SP-xx}, record fields \texttt{Rx}). Modality tags (image, eDNA, record) mark the evidence each family supplies.}
\label{fig:examples}
\end{figure*}

\subsection{Feature extraction}
\label{sec:features}

Taxonomic names are standardised against the GBIF Backbone~\cite{otegui2013content}, giving a sample-by-taxon read-count matrix of 578 fish taxa (519 species and 59 genus-level units).
Seventeen trait fields, from habitat use and migration to diet and body size, come from FishBase and a Yangtze trait dataset~\cite{kang2018dataset}, each value with its source and confidence level.
IUCN categories~\cite{list2004iucn}, national protection classes and alien or invasive status~\cite{pagad2018introducing} supply conservation attributes.

From each image we derive a water mask ($\mathrm{MNDWI}>0$~\cite{xu2006modification}), channel width and sinuosity, and riparian vegetation cover, continuity, fragmentation and built-up share.
Land cover~\cite{karra2021global}, terrain~\cite{azmin2026evaluation} and surface-water history~\cite{pekel2016high} complete the habitat description.
Sites are matched to MERIT-Basins reaches~\cite{lin2019global} for stream order, drainage area and network distances; HydroRIVERS supplies discharge~\cite{lehner2013global}, and the free-flowing-rivers assessment the connectivity status index (CSI)~\cite{grill2019mapping}.
Three dam inventories~\cite{mulligan2020goodd,wang2021geodar,zhang2023global} are merged into 13{,}631 dams and routed along the network (\cref{tab:sources}, \cref{sec:supp-data}).

\section{Benchmark construction}
\label{sec:benchmark}

\bench turns the field data of \cref{sec:data} into questions whose answers are computed exactly by rule.
Each sampling event supplies three linked evidence sources, its Sentinel-2 image, its list of detected fish species and its river-network record, and species names connect every detection to the trait and conservation tables.

\subsection{Task design and question generation}
\label{sec:benchmark-edna}
\label{sec:benchmark-tasks}
\label{sec:benchmark-generation}

To construct species-level evidence, we retain unambiguously identified species with trait records, at least 10 reads and at least 0.05\% of each sample's total fish reads.
This joint filtering follows prior eDNA practice~\cite{perry2024integrated}, with thresholds informed by sequence corroboration in our data (\cref{sec:supp-v10-edna}).
Filtering yields 51{,}209 species records across 3{,}135 samples with at least three retained species (\cref{tab:v10-filtering}).
Six groups organise 31 families over this evidence (\cref{fig:teaser,fig:examples}; \cref{tab:v10-tasks}).
\emph{Imagery} (A) asks about land cover, channel morphology and riparian vegetation from RGB pixels alone; its references are classes of the measurements of \cref{sec:features}, with a difficulty tier for the distance from the class boundary.
\emph{Traits} (B) count, compare or select species using supplied trait cards.
\emph{Diversity} (D) uses taxonomic families, conservation categories, occurrence frequencies and read abundance.
\emph{River network} (E) applies stated thresholds to connectivity, dam and reach records.
\emph{Species knowledge} (F) supplies names without cards.
\emph{Fusion} (C) requires two sources: C1 pairs a landscape reading with a guild count in a $2\times2$ option grid, so the image and the fish list each fix one component of the answer, C2 links migratory traits to downstream dams, and C3 asks what the image supports given its acquisition date.
For evidence $E$ and the deterministic rule $f_t$ of family $t$, the generator computes $y=f_t(E)$ and builds four options with exactly one correct answer, and an independent rule engine then recomputes all 50{,}271 answers from the stored source values.
Option construction controls priors: counting questions offer four consecutive values, answer categories are capped at 30\% per family and split, and option positions are balanced.

\subsection{Evidence attribution and answer revision}
\label{sec:benchmark-revision}

Answers are given in a witness protocol.
Every evidence item, or \emph{witness}, carries an identifier: the image (\texttt{IMG}), each river-record field (\texttt{R1}, \ldots) and each species card (\texttt{SP-01}, \ldots).
A reply states the selected option, the supporting identifiers $S(E)$ that the rule uses, and the \emph{load-bearing} identifiers
\begin{equation}
  L(E)=\bigl\{e\in E:\ f_t(E\setminus\{e\})\neq f_t(E)\bigr\},
  \label{eq:loadbearing}
\end{equation}
the items whose individual removal changes the answer; the engine computes both sets.
The image is one witness, and reliance on it is measured by replacing it.
Counterfactual edits then change the evidence: an edit $T$ maps $E$ to $T(E)$, with reference $y'=f_t(T(E))$.
Edits follow the axes along which ecological evidence changes in practice, namely species identity (a congener or an unrelated species, with the same or a different ecological profile), functional traits, read abundance (across or within the question's threshold) and conservation status, while generic edits add or withdraw an item, replace the image, change a river record or permute the options.
Each edit is labelled by its effect as answer-preserving, answer-changing or letter-changing only, and the reference is ``none'' when no option fits the edited evidence.
A \emph{silent edit} presents $T(E)$ as a fresh question, with no indication that anything changed.
An \emph{announced revision} appends a notice of the change to the original exchange, and the model also states whether its answer changed.
A \emph{revision chain}, reserved for evaluation, applies two to five announced edits in sequence, each step conditioned on the model's own earlier replies.
The data comprise 274{,}181 training, 33{,}854 validation and 73{,}245 test records (\cref{tab:v10-revisions}), and family C1 is withheld from all training records, so it tests the composition of scene reading and guild counting on an unseen family.

\subsection{Partitions, quality control and metrics}
\label{sec:benchmark-validation}
\label{sec:metrics}
Source samples form 442 spatial groups under single-linkage clustering at 25\,km, and each group, with all repeat visits to its sites, stays in one partition, so no group or site is shared between the 39{,}299 training, 3{,}449 validation and 7{,}523 test questions (\cref{tab:v10-splits}).
Seven option-only heuristics, including option length, extreme values and a text prior fitted on the training split, all pass release criteria (\cref{tab:v10-audit}); the text prior reaches 0.171 test accuracy against 0.25 for random choice.
Metrics further score how answers are reached (\cref{sec:supp-metrics}).
\emph{Faithful accuracy} requires the right option with exactly the right load-bearing set.
On silent edits, the \emph{invariance rate} is the share of answer-preserving edits on which a model keeps its answer, and \emph{flip accuracy} the share of answer-changing edits on which it gives the new answer.
\emph{Attribution faithfulness} compares what a model says with what it does: over 10{,}419 single-item removals, it measures agreement between the removed item being in the model's stated load-bearing set and its answer changing.
\emph{Notice dependence} is flip accuracy with an announcement minus flip accuracy without.
For announced revisions, \emph{inertia} is the rate of keeping an answer that had to change, and \emph{redundancy over-reaction} the rate of changing it after an edit to a cited but redundant item.

\section{\method: verifier-guided learning}
\label{sec:method}

\begin{figure*}[t]
  \centering
  \includegraphics[width=\textwidth]{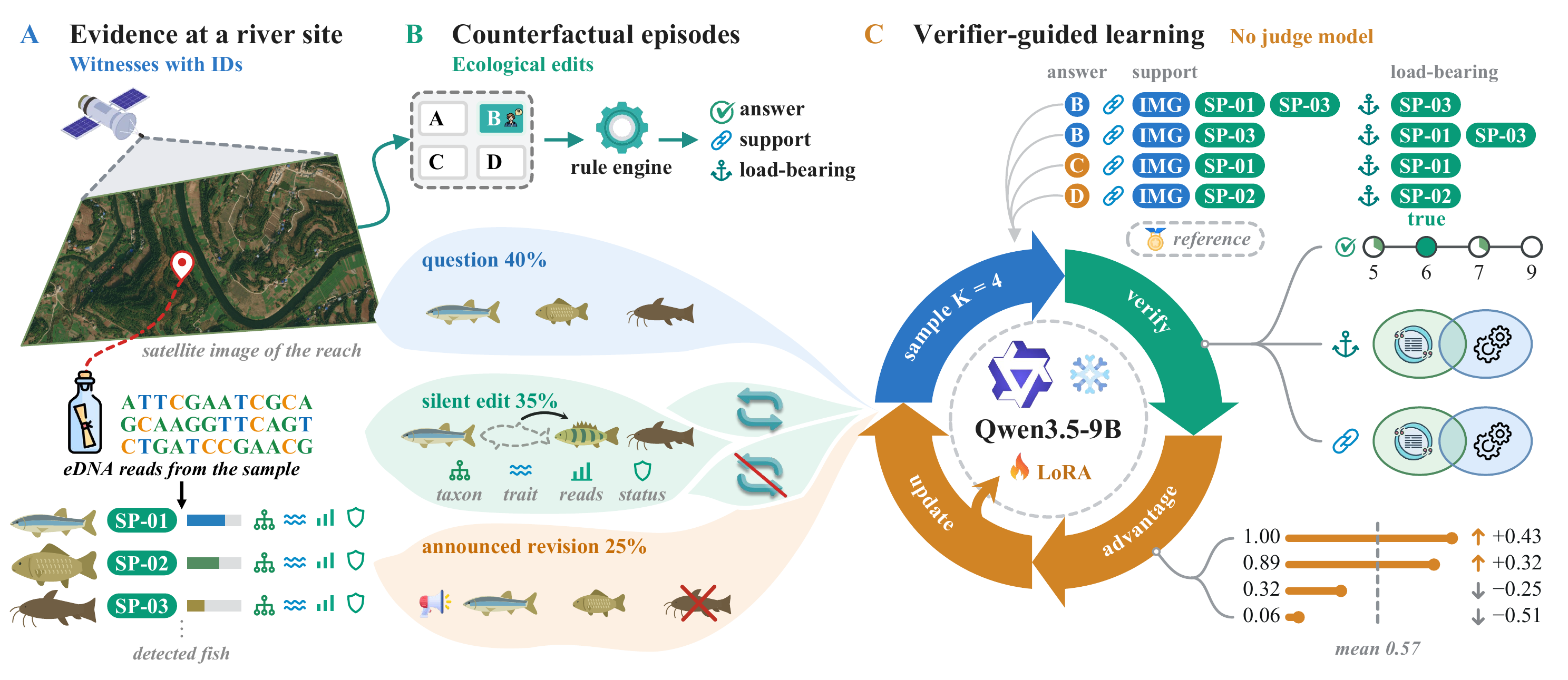}
  \caption{\textbf{\method.} (A) Evidence at a river site is itemised as witnesses with identifiers. (B) The rule engine turns each question into verifiable episodes: the question, silent edits that preserve or flip the answer, and announced revisions. (C) Four sampled replies are scored by the engine on answer, load-bearing and support sets, comparing the cited set (quote icon) with the rule-derived set (gears); group-relative advantages update a low-rank adapter on a frozen Qwen3.5-9B. No judge model is involved.}
  \label{fig:method}
\end{figure*}

The engine that verifies the benchmark can verify any reply.
\method turns this property into a training signal: an MLLM learns to answer, attribute and revise by reinforcement on rule-scored replies, with neither reference reasoning nor a judge model (\cref{fig:method}).

\subsection{Verifiable episodes}
\label{sec:method-episodes}

An episode is one conversation $x$ drawn from the training records: an original question (40\%), a silently edited evidence state (35\%) or an announced revision (25\%).
The policy $\pi_\theta$ is an MLLM that emits a reply $a$ in the witness protocol: an option, a support set and a load-bearing set, preceded for revisions by a statement of whether the answer changed.
Every episode carries the rule-derived reference of its own evidence state, so nothing has to be paired during training.
Silent edits supply answer-preserving and answer-changing versions of the same evidence.
Recalling the answer to the original question fails the answer-changing version, and reacting to any visible difference fails the answer-preserving one, so the one strategy that earns reward on both is to read the evidence.

\subsection{Verifier reward}
\label{sec:method-reward}

For a parsed reply with option $o$ and cited sets $\hat{S}$ and $\hat{L}$, the reward is the weighted mean over the terms present,
\begin{equation}
  r(a)=\frac{\sum_{k}w_k\,s_k}{\sum_{k}w_k},\qquad k\in\{\mathrm{ans},\mathrm{lb},\mathrm{sup},\mathrm{chg}\},
  \label{eq:reward}
\end{equation}
with $s_{\mathrm{lb}}=\mathrm{F}_1(\hat{L},L)$, $s_{\mathrm{sup}}=\mathrm{F}_1(\hat{S},S)$, and, for revisions only, $s_{\mathrm{chg}}\in\{0,1\}$ for a correct statement of whether the answer changed.
The answer score is graded:
\begin{equation}
  s_{\mathrm{ans}}=
  \begin{cases}
    1 & o=y,\\
    \rho\,c_t(o,y) & o\neq y,
  \end{cases}
  \label{eq:graded}
\end{equation}
where $c_t\in[0,1)$ measures closeness under the family rule: $1-|\Delta|/3$ for counts and ordered habitat classes, Jaccard overlap for species sets, and the fraction of correct components for composite answers such as C1.
With $\rho=0.5$ a near miss earns at most half credit, so exactness always pays.
When the reference is ``none'', every option scores zero.
The weights are $(w_{\mathrm{ans}},w_{\mathrm{lb}},w_{\mathrm{sup}},w_{\mathrm{chg}})=(0.6,0.25,0.15,0.15)$, and an unparsable reply receives $-0.2$.
The reward is thus exact, graded and attribution-aware: a count one species off is told apart from one three off, and the model is paid for naming the evidence its answer depends on.

\subsection{Group-relative policy optimisation}
\label{sec:method-opt}

\begin{figure}[t]
  \centering
  \includegraphics[width=\linewidth]{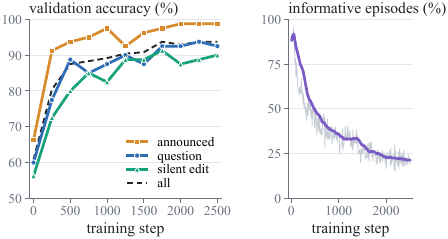}
  \caption{\textbf{Training dynamics of \method.} Greedy validation accuracy by record format (left) and the share of training episodes whose sampled replies earn different rewards and so carry gradient (right).}
  \label{fig:curves}
\end{figure}

For each episode $x_i$ we sample $K=4$ replies at temperature 1 and form group-relative advantages~\cite{williams1992simple,rennie2017self,shao2024deepseekmath} against the mean reward $\bar{r}_i$ of the group.
Identical replies are merged into the set $\mathcal{C}_i$ of distinct candidates, with
$A_{ic}=\tfrac{1}{K}\sum_{k:\,a_{ik}=c}\bigl(r(a_{ik})-\bar{r}_i\bigr)$.
The update minimises
\begin{equation}
  \mathcal{L}(\theta)=-\frac{1}{N}\sum_{i=1}^{N}\sum_{c\in\mathcal{C}_i}A_{ic}\,\frac{1}{|c|}\sum_{t=1}^{|c|}\log\pi_\theta\bigl(c_t\mid x_i,c_{<t}\bigr).
  \label{eq:loss}
\end{equation}
Replies are sampled from the unmodified policy distribution, so the log-probabilities in \cref{eq:loss} are those of the sampler; the inner mean normalises each candidate by its length.
With probability 0.5 the reference reply $a_i^{*}$ joins $\mathcal{C}_i$ with advantage $r(a_i^{*})-\bar{r}_i$ when this is positive.
It acts as a demonstration whose weight shrinks to zero as the policy's own replies reach the reference reward.
Under a fixed token budget the gradient step keeps the candidates with the largest $|A_{ic}|$ (\cref{alg:method}).
Episodes whose samples all earn the same reward contribute nothing and cost no backward pass, so computation concentrates on the evidence states the policy is unsure about.

\begin{algorithm}[t]
  \caption{One \method update}
  \label{alg:method}
  \small
  \begin{algorithmic}[1]
    \Require episodes $\{x_i\}_{i=1}^{N}$, policy $\pi_\theta$, rule engine $r(\cdot)$, $K$, $q$
    \For{each episode $x_i$}
      \State sample $a_{i1},\dots,a_{iK}\sim\pi_\theta(\cdot\mid x_i)$
      \State $r_{ik}\gets r(a_{ik})$ by \cref{eq:reward}; \ $\bar{r}_i\gets\tfrac{1}{K}\sum_k r_{ik}$
      \State $\mathcal{C}_i\gets$ distinct replies; \ $A_{ic}\gets\tfrac{1}{K}\sum_{k:a_{ik}=c}(r_{ik}-\bar{r}_i)$
      \State with probability $q$, if $r(a_i^{*})>\bar{r}_i$: add $a_i^{*}$ to $\mathcal{C}_i$
      \Statex \hspace{\algorithmicindent} with $A_{ia^{*}}\gets r(a_i^{*})-\bar{r}_i$
    \EndFor
    \State keep the candidates with the largest $|A_{ic}|$ in the token budget
    \State $\theta\gets\theta-\eta\,\nabla_\theta\mathcal{L}(\theta)$ with $\mathcal{L}$ of \cref{eq:loss}
  \end{algorithmic}
\end{algorithm}

\begin{table*}[t]
  \centering
  \scriptsize
  \setlength{\tabcolsep}{2.6pt}
  \renewcommand{\arraystretch}{1.02}
  \begin{tabular}{@{}c@{\hspace{3pt}}l@{\hspace{5pt}}*{8}{c}@{\hspace{14.5pt}}}
  \toprule
   & & \multicolumn{1}{c}{\rlap{\rotatebox{58}{DeepSeek 4.1}}} & \multicolumn{1}{c}{\rlap{\rotatebox{58}{Qwen3.8 Max}}} & \multicolumn{1}{c}{\rlap{\rotatebox{58}{GLM-5.3}}} & \multicolumn{1}{c}{\rlap{\rotatebox{58}{Kimi K3}}} & \multicolumn{1}{c}{\rlap{\rotatebox{58}{Gemini 4}}} & \multicolumn{1}{c}{\rlap{\rotatebox{58}{GPT-6 Astra}}} & \multicolumn{1}{c}{\rlap{\rotatebox{58}{Fable 5.1}}} & \multicolumn{1}{c@{\hspace{14.5pt}}}{\rlap{\rotatebox{58}{\textbf{\method}}}} \\
  \midrule
  \grp{A}{A1} & Nearshore cover & \hc{34}{67.1} & \hc{41}{76.4} & \hc{30}{62.1} & \hc{36}{70.2} & \hc{47}{83.9} & \hc{44}{80.1} & \hc{53}{\best{91.3}} & \hc{37}{71.4} \\
  \grp{A}{A2} & Land-cover mix & \hc{34}{67.1} & \hc{41}{76.3} & \hc{32}{64.7} & \hc{36}{69.5} & \hc{51}{\best{89.2}} & \hc{45}{81.3} & \hc{48}{85.5} & \hc{45}{81.8} \\
  \grp{A}{A3} & Channel width & \hc{43}{78.4} & \hc{23}{54.1} & \hc{28}{59.5} & \hc{34}{67.6} & \hc{41}{75.7} & \hc{47}{\best{83.8}} & \hc{41}{75.7} & \hc{43}{78.4} \\
  \grp{A}{A4} & Water fraction & \hc{32}{64.6} & \hc{31}{63.2} & \hc{31}{63.7} & \hc{38}{72.0} & \hc{44}{80.5} & \hc{39}{73.4} & \hc{51}{\best{88.2}} & \hc{48}{85.2} \\
  \grp{A}{A5} & Sinuosity & \hc{29}{61.3} & \hc{11}{38.7} & \hc{8}{35.5} & \hc{14}{41.9} & \hc{45}{\best{80.6}} & \hc{29}{61.3} & \hc{32}{64.5} & \hc{16}{45.2} \\
  \grp{A}{A6} & Bank vegetation & \hc{14}{42.9} & \hc{15}{44.2} & \hc{9}{35.8} & \hc{20}{50.0} & \hc{29}{61.5} & \hc{24}{54.9} & \hc{33}{\best{65.9}} & \hc{19}{48.2} \\
  \grp{A}{A7} & Built-up bank & \hc{25}{56.0} & \hc{26}{57.6} & \hc{16}{45.2} & \hc{23}{54.0} & \hc{37}{\best{70.8}} & \hc{29}{60.8} & \hc{36}{70.4} & \hc{31}{64.0} \\
  \addlinespace[2pt]
  \grp{B}{B1} & Dominant guild & \hc{12}{40.4} & \hc{38}{72.8} & \hc{59}{\best{98.7}} & \hc{47}{84.1} & \hc{46}{82.8} & \hc{50}{88.1} & \hc{55}{94.0} & \hc{58}{98.0} \\
  \grp{B}{B3} & Unique carrier & \hc{55}{94.1} & \hc{58}{98.0} & \hc{60}{99.6} & \hc{57}{96.4} & \hc{59}{98.4} & \hc{59}{98.6} & \hc{59}{98.8} & \hc{60}{\best{100.0}} \\
  \grp{B}{B4} & Paired profile & \hc{52}{89.7} & \hc{53}{91.2} & \hc{54}{92.0} & \hc{55}{94.2} & \hc{55}{93.7} & \hc{58}{97.0} & \hc{59}{99.0} & \hc{60}{\best{100.0}} \\
  \grp{B}{B5} & Gated trace & \hc{31}{63.6} & \hc{38}{72.7} & \hc{45}{81.8} & \hc{31}{63.6} & \hc{45}{81.8} & \hc{45}{81.8} & \hc{53}{\best{90.9}} & \hc{53}{\best{90.9}} \\
  \grp{B}{B6} & Status count & \hc{26}{58.0} & \hc{42}{76.9} & \hc{55}{\best{93.7}} & \hc{49}{86.0} & \hc{47}{83.9} & \hc{52}{90.2} & \hc{53}{91.6} & \hc{28}{60.1} \\
  \addlinespace[2pt]
  \grp{C}{C1} & Scene \& fish$^{\dagger}$ & \hc{18}{47.5} & \hc{33}{66.0} & \hc{42}{77.2} & \hc{39}{73.5} & \hc{43}{78.4} & \hc{45}{81.5} & \hc{52}{\best{90.1}} & \hc{32}{64.8} \\
  \grp{C}{C2} & Dam \& migrants & \hc{39}{73.5} & \hc{48}{84.5} & \hc{58}{97.0} & \hc{54}{93.0} & \hc{55}{94.0} & \hc{56}{94.5} & \hc{57}{96.5} & \hc{60}{\best{100.0}} \\
  \grp{C}{C3} & Image timing & \hc{32}{65.2} & \hc{37}{70.8} & \hc{48}{84.6} & \hc{47}{83.1} & \hc{50}{87.6} & \hc{52}{89.5} & \hc{54}{92.9} & \hc{59}{\best{98.5}} \\
  \midrule
  \multicolumn{2}{@{}>{\columncolor{headgray}[0pt][\tabcolsep]}l}{\textbf{All} (7{,}523)} & \cellcolor{headgray}76.6 & \cellcolor{headgray}81.9 & \cellcolor{headgray}85.5 & \cellcolor{headgray}85.7 & \cellcolor{headgray}89.3 & \cellcolor{headgray}89.4 & \cellcolor{headgray}\best{93.7} & \cellcolor{headgray}90.9 \\
  \bottomrule
  \end{tabular}%
  \hfill
  \begin{tabular}{@{}c@{\hspace{3pt}}l@{\hspace{5pt}}*{8}{c}@{\hspace{14.5pt}}}
  \toprule
   & & \multicolumn{1}{c}{\rlap{\rotatebox{58}{DeepSeek 4.1}}} & \multicolumn{1}{c}{\rlap{\rotatebox{58}{Qwen3.8 Max}}} & \multicolumn{1}{c}{\rlap{\rotatebox{58}{GLM-5.3}}} & \multicolumn{1}{c}{\rlap{\rotatebox{58}{Kimi K3}}} & \multicolumn{1}{c}{\rlap{\rotatebox{58}{Gemini 4}}} & \multicolumn{1}{c}{\rlap{\rotatebox{58}{GPT-6 Astra}}} & \multicolumn{1}{c}{\rlap{\rotatebox{58}{Fable 5.1}}} & \multicolumn{1}{c@{\hspace{14.5pt}}}{\rlap{\rotatebox{58}{\textbf{\method}}}} \\
  \midrule
  \grp{D}{D1} & Threatened taxa & \hc{56}{94.8} & \hc{56}{94.8} & \hc{60}{\best{100.0}} & \hc{58}{97.9} & \hc{59}{98.5} & \hc{59}{98.2} & \hc{60}{99.4} & \hc{60}{\best{100.0}} \\
  \grp{D}{D2} & Detection check & \hc{58}{98.0} & \hc{59}{99.2} & \hc{60}{99.6} & \hc{59}{99.2} & \hc{59}{98.4} & \hc{60}{\best{100.0}} & \hc{60}{\best{100.0}} & \hc{60}{\best{100.0}} \\
  \grp{D}{D3} & Site comparison & \hc{53}{91.2} & \hc{54}{92.1} & \hc{59}{98.2} & \hc{59}{98.2} & \hc{57}{96.5} & \hc{57}{96.5} & \hc{60}{\best{100.0}} & \hc{60}{\best{100.0}} \\
  \grp{D}{D4} & Rare species & \hc{13}{41.1} & \hc{23}{53.9} & \hc{33}{66.7} & \hc{36}{69.5} & \hc{40}{75.2} & \hc{41}{76.6} & \hc{53}{\best{91.5}} & \hc{44}{79.4} \\
  \grp{D}{D5} & Shared species & \hc{30}{62.7} & \hc{46}{82.9} & \hc{57}{\best{96.8}} & \hc{52}{90.5} & \hc{51}{88.6} & \hc{54}{92.4} & \hc{55}{94.3} & \hc{45}{81.7} \\
  \grp{D}{D6} & Family richness & \hc{14}{42.3} & \hc{39}{74.3} & \hc{58}{\best{97.9}} & \hc{46}{83.1} & \hc{45}{81.0} & \hc{49}{85.8} & \hc{55}{93.4} & \hc{55}{93.3} \\
  \grp{D}{D7} & Read dominance & \hc{60}{99.8} & \hc{60}{99.4} & \hc{60}{99.8} & \hc{60}{99.8} & \hc{60}{99.8} & \hc{60}{99.8} & \hc{60}{\best{100.0}} & \hc{60}{\best{100.0}} \\
  \grp{D}{D8} & Low-read taxa & \hc{7}{33.6} & \hc{16}{44.6} & \hc{26}{57.0} & \hc{26}{58.0} & \hc{31}{63.8} & \hc{38}{72.2} & \hc{49}{\best{85.8}} & \hc{47}{83.2} \\
  \grp{D}{D9} & Dominance class & \hc{58}{97.2} & \hc{53}{91.4} & \hc{52}{89.7} & \hc{56}{95.5} & \hc{56}{94.5} & \hc{57}{96.2} & \hc{60}{\best{99.7}} & \hc{59}{99.0} \\
  \addlinespace[2pt]
  \grp{E}{E1} & Connectivity & \hc{57}{96.4} & \hc{58}{97.8} & \hc{59}{98.9} & \hc{59}{98.6} & \hc{59}{99.2} & \hc{60}{\best{100.0}} & \hc{60}{99.4} & \hc{60}{\best{100.0}} \\
  \grp{E}{E2} & Reach type & \hc{44}{79.5} & \hc{38}{72.4} & \hc{45}{81.4} & \hc{47}{83.3} & \hc{52}{90.0} & \hc{54}{92.9} & \hc{57}{95.7} & \hc{60}{\best{100.0}} \\
  \addlinespace[2pt]
  \grp{F}{F1} & Non-native fish & \hc{60}{99.5} & \hc{60}{\best{100.0}} & \hc{60}{99.5} & \hc{60}{99.5} & \hc{59}{99.1} & \hc{60}{99.5} & \hc{60}{\best{100.0}} & \hc{59}{98.6} \\
  \grp{F}{F3} & Marine strays & \hc{60}{\best{100.0}} & \hc{60}{\best{100.0}} & \hc{58}{98.0} & \hc{58}{98.0} & \hc{60}{\best{100.0}} & \hc{58}{98.0} & \hc{60}{\best{100.0}} & \hc{42}{77.5} \\
  \grp{F}{F4} & Major carps & \hc{60}{99.8} & \hc{60}{99.8} & \hc{59}{99.1} & \hc{59}{99.1} & \hc{60}{99.5} & \hc{59}{99.1} & \hc{60}{\best{100.0}} & \hc{60}{\best{100.0}} \\
  \grp{F}{F5} & Large-bodied & \hc{60}{99.6} & \hc{60}{99.6} & \hc{60}{99.6} & \hc{60}{\best{100.0}} & \hc{60}{99.6} & \hc{59}{99.2} & \hc{60}{\best{100.0}} & \hc{60}{99.6} \\
  \grp{F}{F6} & Sea-route fish & \hc{58}{97.4} & \hc{60}{\best{100.0}} & \hc{60}{\best{100.0}} & \hc{60}{\best{100.0}} & \hc{60}{\best{100.0}} & \hc{60}{\best{100.0}} & \hc{60}{\best{100.0}} & \hc{58}{97.4} \\
  \bottomrule
  \end{tabular}
  \caption{\textbf{Question accuracy (\%) on the \bench test split by family.} Cell shading encodes accuracy and bold marks the best system in each row. \method is our method on the open Qwen3.5-9B; the other columns are API-served systems. $^{\dagger}$C1 is withheld from all \method training. Family identifiers follow the generator, which has no B2 or F2.}
  \label{tab:family}
\end{table*}

\subsection{Supervised counterpart}
\label{sec:method-sup}

A supervised objective can also use the edits.
For a question with answer distribution $p_E$ over the options and an edit $T$, we add to the cross-entropy on the reference reply a consistency term
\begin{equation}
  \mathcal{L}_{\mathrm{cf}}=
  \begin{cases}
    \mathrm{KL}_{\mathrm{sym}}\bigl(\sigma_T(p_E),\,p_{T(E)}\bigr) & y'=\sigma_T(y),\\[2pt]
    \bigl[\log p_{T(E)}(y)-\log p_E(y)+m\bigr]_{+} & \text{otherwise},
  \end{cases}
  \label{eq:cf}
\end{equation}
where $\sigma_T$ is the option permutation of the edit (the identity for answer-preserving edits) and $m=1$.
This objective needs paired records and constrains the answer letter alone, whereas \method needs neither pairing nor a differentiable target and rewards the cited evidence with the answer (\cref{tab:ablation}).

\subsection{Implementation and training dynamics}
\label{sec:method-impl}

The backbone is Qwen3.5-9B, an open-weight model of the Qwen line~\cite{bai2025qwen3,team2026qwen3}, kept frozen.
Low-rank adapters~\cite{hu2021lora} of rank 32 on the linear projections of the language model give 86.6M trainable parameters, 0.91\% of the model.
Training covers 80{,}000 episodes in 2{,}500 steps with AdamW, a peak learning rate of $5\times10^{-5}$ and cosine decay, and takes 17.5 hours on two H100 GPUs; replies are produced directly, without a reasoning block (\cref{sec:supp-method}).

On 240 fixed validation records (\cref{fig:curves}), most of the gain arrives within 500 steps: accuracy rises from 60.8\% to 87.5\%, and load-bearing and support F1 from 0.54 to 0.98 and 1.00.
Accuracy then climbs to 93.8\% while the share of informative episodes falls from 71\% in the first 250 steps to 21\% in the last.

\begin{table*}[t]
  \centering
  \footnotesize
  \begin{minipage}[t]{0.485\textwidth}
  \vspace{0pt}
  \centering
  \setlength{\tabcolsep}{3.6pt}
  \renewcommand{\arraystretch}{0.98}
  \begin{tabular}{@{}l@{\hspace{2pt}}rrrr}
  \toprule
  Metric (\%) & \multicolumn{1}{c}{Q3.5-9B} & \multicolumn{1}{c}{DeepSeek} & \multicolumn{1}{c}{GLM} & \multicolumn{1}{c}{\cellcolor{ours}\textbf{Ours}} \\
  \midrule
  \multicolumn{5}{@{}l}{\textcolor{grpA}{\rule{2.2pt}{6.5pt}}\hspace{3pt}\textbf{Questions (7{,}523)}} \\
  \hspace{5pt}Accuracy \up & 62.1 & 76.6 & 85.5 & \cellcolor{ours}\best{90.9} \\
  \hspace{5pt}Faithful accuracy \up & 21.3 & 64.5 & 68.0 & \cellcolor{ours}\best{88.5} \\
  \hspace{5pt}Load-bearing F1 \up & 43.6 & 86.8 & 80.4 & \cellcolor{ours}\best{98.3} \\
  \addlinespace[2pt]
  \multicolumn{5}{@{}l}{\textcolor{grpB}{\rule{2.2pt}{6.5pt}}\hspace{3pt}\textbf{Silent edits (32{,}461)}} \\
  \hspace{5pt}Accuracy \up & 53.0 & 67.7 & 83.4 & \cellcolor{ours}\best{91.0} \\
  \hspace{5pt}Invariance rate \up & 87.8 & 87.6 & 88.0 & \cellcolor{ours}\best{95.2} \\
  \hspace{5pt}Flip accuracy \up & 35.9 & 49.7 & 74.9 & \cellcolor{ours}\best{89.0} \\
  \hspace{5pt}Permutation equivariance \up & 69.3 & 83.1 & 88.0 & \cellcolor{ours}\best{95.8} \\
  \hspace{5pt}Attribution faithfulness \up & 61.9 & 82.3 & 87.4 & \cellcolor{ours}\best{95.3} \\
  \hspace{5pt}Notice dependence \down & 9.3 & 30.2 & 10.4 & \cellcolor{ours}\best{4.2} \\
  \addlinespace[2pt]
  \multicolumn{5}{@{}l}{\textcolor{grpC}{\rule{2.2pt}{6.5pt}}\hspace{3pt}\textbf{Announced revisions (25{,}738)}} \\
  \hspace{5pt}Accuracy \up & 70.3 & 90.1 & 91.8 & \cellcolor{ours}\best{95.7} \\
  \hspace{5pt}``None'' F1 \up & 53.7 & 82.9 & 88.3 & \cellcolor{ours}\best{98.0} \\
  \hspace{5pt}Inertia \down & 6.9 & 15.1 & 8.1 & \cellcolor{ours}\best{2.0} \\
  \hspace{5pt}Redundancy over-reaction \down & 65.1 & 14.9 & 9.5 & \cellcolor{ours}\best{5.8} \\
  \addlinespace[2pt]
  \multicolumn{5}{@{}l}{\textcolor{grpD}{\rule{2.2pt}{6.5pt}}\hspace{3pt}\textbf{Revision chains (7{,}523)}} \\
  \hspace{5pt}Final-step accuracy \up & 48.1 & 72.7 & 80.0 & \cellcolor{ours}\best{81.0} \\
  \hspace{5pt}Recovery rate \up & 22.1 & 29.8 & \best{39.9} & \cellcolor{ours}38.5 \\
  \addlinespace[2pt]
  \multicolumn{5}{@{}l}{\textcolor{grpE}{\rule{2.2pt}{6.5pt}}\hspace{3pt}\textbf{Ecological error profile}} \\
  \hspace{5pt}Conservation items \up & 67.8 & 81.6 & 88.1 & \cellcolor{ours}\best{94.7} \\
  \hspace{5pt}Species-count MAE \down & 0.86 & 0.45 & \best{0.12} & \cellcolor{ours}\best{0.12} \\
  \bottomrule
  \end{tabular}
  \captionof{table}{\textbf{Does the answer follow the evidence?} Full witness protocol on the test split. Q3.5-9B: zero-shot Qwen3.5-9B; Ours: the same model after \method training. Values in \% except the count error (species).}
  \label{tab:behaviour}
  \end{minipage}\hfill
  \begin{minipage}[t]{0.485\textwidth}
  \vspace{0pt}
  \centering
  \setlength{\tabcolsep}{3.4pt}
  \begin{tabular}{@{}l@{\hspace{8pt}}cc@{\hspace{7pt}}cc@{\hspace{7pt}}cc}
  \toprule
   & \multicolumn{2}{c}{DeepSeek 4.1} & \multicolumn{2}{c}{GLM-5.3} & \multicolumn{2}{c}{\textbf{\method}} \\
  \cmidrule(lr){2-3}\cmidrule(lr){4-5}\cmidrule(l){6-7}
  Edit axis & Inv. & Flip & Inv. & Flip & Inv. & Flip \\
  \midrule
  \textcolor{grpB}{\rule{2.2pt}{6pt}}\hspace{3pt}Species identity & \hc{55}{92.9} & \hc{23}{45.2} & \hc{56}{94.3} & \hc{44}{76.5} & \hc{59}{99.0} & \hc{49}{84.0} \\
  \textcolor{grpB}{\rule{2.2pt}{6pt}}\hspace{3pt}Functional trait & \hc{54}{91.6} & \hc{7}{21.0} & \hc{55}{91.8} & \hc{46}{79.5} & \hc{60}{99.9} & \hc{56}{93.9} \\
  \textcolor{grpD}{\rule{2.2pt}{6pt}}\hspace{3pt}Read abundance & \hc{54}{90.8} & \hc{40}{70.3} & \hc{47}{80.6} & \hc{48}{82.4} & \hc{59}{98.1} & \hc{53}{89.7} \\
  \textcolor{grpD}{\rule{2.2pt}{6pt}}\hspace{3pt}Conservation status & \hc{52}{88.6} & \hc{2}{12.7} & \hc{53}{90.0} & \hc{16}{34.2} & \hc{58}{96.6} & \hc{54}{91.1} \\
  \textcolor{grpF}{\rule{2.2pt}{6pt}}\hspace{3pt}Item added / withdrawn & \hc{54}{90.7} & \hc{28}{51.7} & \hc{54}{91.7} & \hc{47}{81.0} & \hc{59}{98.2} & \hc{55}{92.0} \\
  \textcolor{grpE}{\rule{2.2pt}{6pt}}\hspace{3pt}River record & \hc{55}{92.7} & \hc{49}{83.4} & \hc{54}{90.7} & \hc{56}{93.6} & \hc{60}{99.6} & \hc{59}{99.0} \\
  \textcolor{grpA}{\rule{2.2pt}{6pt}}\hspace{3pt}Image replaced & \hc{32}{57.9} & \hc{32}{58.3} & \hc{32}{58.0} & \hc{35}{63.0} & \hc{40}{69.4} & \hc{48}{81.6} \\
  \bottomrule
  \end{tabular}
  \captionof{table}{\textbf{Silent edits by axis.} Invariance rate (Inv.) on answer-preserving and flip accuracy (Flip) on answer-changing edits, in \%.}
  \label{tab:axes}
  \vspace{4pt}
  \setlength{\tabcolsep}{3.4pt}
  \begin{tabular}{@{}lcccccc@{}}
    \toprule
    Variant & Acc. & Flip & Attr. & Faith. & Rev. & Chain \\
    \midrule
    Supervised, same records & 87.8 & 81.6 & 88.9 & 82.4 & 92.1 & 74.6 \\
    \quad + consistency term (\cref{eq:cf}) & 88.6 & 85.2 & 91.7 & 84.9 & 93.5 & 77.2 \\
    \midrule
    \method, questions only & 88.2 & 70.5 & 82.6 & 81.3 & 83.8 & 64.7 \\
    \method, 0/1 answer reward & 89.5 & 87.1 & 94.2 & 86.7 & 94.6 & 79.2 \\
    \method, no reference replies & 88.7 & 85.6 & 92.8 & 85.4 & 93.9 & 77.5 \\
    \rowcolor{ours}
    \multicolumn{1}{@{}>{\columncolor{ours}[0pt][\tabcolsep]}l}{\textbf{\method} (full)} & \textbf{90.9} & \textbf{89.0} & \textbf{95.3} & \textbf{88.5} & \textbf{95.7} & \multicolumn{1}{>{\columncolor{ours}[\tabcolsep][0pt]}c@{}}{\textbf{81.0}} \\
    \bottomrule
  \end{tabular}
  \captionof{table}{\textbf{Ablation} on the test split (\%): question accuracy, silent flip accuracy, attribution faithfulness, faithful accuracy, announced-revision accuracy and final-step chain accuracy. Zero-shot values are in \cref{tab:behaviour}.}
  \label{tab:ablation}
  \end{minipage}
\end{table*}

\section{Experiments}
\label{sec:experiments}

\subsection{Setup}
\label{sec:setup}

We evaluate the seven API-served MLLMs of \cref{tab:family} and Qwen3.5-9B before and after \method training.
All systems receive identical prompts in the witness protocol; API systems use default decoding, with reasoning on at \texttt{low} effort except for DeepSeek 4.1, where it is off (\cref{tab:supp-systems}), and all are scored by the same script on the withheld test split, with the record counts of \cref{tab:behaviour}.
\Cref{tab:family} reports question accuracy for all systems; \cref{tab:behaviour,tab:axes} follow the full protocol on the zero-shot Qwen3.5-9B, DeepSeek 4.1, GLM-5.3 and \method.

\subsection{Question answering}
\label{sec:results-qa}

API systems answer between 76.6\% and 93.7\% of the test questions, and the six task groups separate by the evidence they use (\cref{tab:family}).
Species knowledge and River network are close to solved, at 98\% and 88\% or above.
Trait and Diversity questions spread the systems apart, most of all in counting: on rare species (D4) and low-read taxa (D8), accuracy runs from 41.1\% and 33.6\% for DeepSeek 4.1 to 91.5\% and 85.8\% for Fable 5.1.
Imagery keeps the most headroom: it is the lowest group for every system, and no system exceeds 81\% on group A or 66\% on bank vegetation (A6).
\method answers 90.9\% of the questions (95\% CI 90.2--91.5), 28.8 points above its backbone.
It thereby reaches the range of Gemini 4 (89.3\%), GPT-6 Astra (89.4\%) and Fable 5.1 (93.7\%), which reason before answering while \method replies directly, and answers every River network question.

\subsection{Do answers follow the evidence?}
\label{sec:results-evidence}

Accuracy overstates the use of evidence.
DeepSeek 4.1 keeps its answer on 87.6\% of answer-preserving silent edits, yet reaches the new answer on 49.7\% of answer-changing ones; told that evidence changed, it reaches 79.9\% (\cref{tab:behaviour}).
This 30.2-point notice dependence shows a model that can apply the rule but fails to re-read evidence.
GLM-5.3 with reasoning enabled is steadier, at 74.9\% flip accuracy, and still leaves a quarter of answer-changing edits unfollowed.
\Cref{tab:axes} locates the failure.
For both models flip accuracy is highest for river records (83.4\% and 93.6\%), about which a model holds no prior, and lowest for conservation status (12.7\% and 34.2\%), where the edited card contradicts what the model remembers about the species.

Stated evidence is weaker than answering: faithful accuracy is 64.5\% and 68.0\% for the API models, against accuracies of 76.6\% and 85.5\%, and the load-bearing sets stated by the zero-shot 9B model predict its own behaviour with an F1 of 25.3\%.
After an announced change, DeepSeek 4.1 keeps an answer that had to change in 15.1\% and GLM-5.3 in 8.1\%, while the 9B model changes its answer after 65.1\% of edits to cited but redundant items.
Over chains, final-step accuracy falls to 72.7\% and 80.0\%, and no system repairs more than 40\% of its errors at the next step.

\subsection{Results of \method and ablation}
\label{sec:results-ablation}

\method closes most of these gaps (\cref{tab:behaviour}).
It follows 89.0\% of answer-changing silent edits and keeps 95.2\% of answers that should stand; on the four ecological axes it follows 84.0--93.9\% and respects 96.6--99.9\% (\cref{tab:axes}).
Attributions become statements about the model's own behaviour: across 10{,}419 removal probes, an item being declared load-bearing agrees with its removal changing the answer in 95.3\% of cases, and faithful accuracy rises from 21.3\% to 88.5\%.
Revision chains never appear in training, yet final-step accuracy reaches 81.0\%, from 48.1\%, and every step is correct in 69.7\% of chains (\cref{tab:supp-chain}).
The vision tower and merger stay frozen, so every gain on images comes from the language side: Imagery reaches 72.3\%, above five of the seven API systems, and 81.6\% of silent image replacements are followed, against 58.3\% and 63.0\% (\cref{tab:supp-imagery}).
Test sites lie outside all training groups, and \cref{sec:supp-further} adds per-family zero-shot accuracy, vision-side adapters, family hold-outs and region-level image edits.

\Cref{tab:ablation} isolates the ingredients of \method.
Counterfactual episodes matter most: trained on questions alone, the model keeps 88.2\% accuracy but follows 70.5\% of answer-changing silent edits and ends revision chains at 64.7\%.
The graded, attribution-aware reward adds 1.9 points of flip accuracy and 1.8 of faithful accuracy over a 0/1 answer reward, and reference replies add 3.4 and 3.1.
Supervised training on the same records reaches 81.6\% flip accuracy, the consistency term of \cref{eq:cf} raises it to 85.2\%, and \method exceeds both on every metric.

\section{Conclusion}
\label{sec:conclusion}

\bench pairs field eDNA with satellite imagery and river-network records and computes every reference by rule, scoring what a model answers, what the answer rests on, and whether both adapt to changing evidence.
On this benchmark, current MLLMs answer well while following evidence poorly, leaving a quarter to half of answer-changing silent edits unfollowed and revealing a heavy reliance on static priors.
Yet these same rules serve as a reward: trained with \method, an open 9B model reaches frontier model accuracy, follows 89\% of such edits, and grounds its decisions in verifiable evidence.
Bridging static prediction and dynamic ecological reasoning, this work opens a path toward trustworthy, evidence-driven environmental science.

\label{sec:main-end}

\clearpage

\section*{LLM Usage Statement}

\noindent\textbf{Writing.} We used Claude (Anthropic) to revise, condense and polish author-written text for clarity and grammar in the abstract, the introduction and the figure captions. The authors wrote the original text, and checked every claim and number in the revised text against the experimental records.

\noindent\textbf{Research.} Multimodal LLMs are the object of study in this paper: seven API-served models are evaluated and Qwen3.5-9B is the backbone trained with \method, as described in \cref{sec:experiments,sec:method}. No LLM produced benchmark content: questions are instantiated from templates, and reference answers and evidence sets are computed by the rule engine. No LLM acts as a judge in evaluation or training.

The authors take full responsibility for the content of this paper.

{
    \small
    \bibliographystyle{ieeenat_fullname}
    \bibliography{main}

@String(CVPR= {IEEE Conf. Comput. Vis. Pattern Recog.})

@String(ICCV= {Int. Conf. Comput. Vis.})

@String(CVPR  = {CVPR})

@String(ICCV  = {ICCV})

@inproceedings{gao2023enabling,
  title={Enabling large language models to generate text with citations},
  author={Gao, Tianyu and Yen, Howard and Yu, Jiatong and Chen, Danqi},
  booktitle={Proceedings of the 2023 Conference on Empirical Methods in Natural Language Processing},
  pages={6465--6488},
  year={2023}
}

@inproceedings{gardner2020evaluating,
  title={Evaluating models' local decision boundaries via contrast sets},
  author={Gardner, Matt and Artzi, Yoav and Basmov, Victoria and Berant, Jonathan and Bogin, Ben and Chen, Sihao and Dasigi, Pradeep and Dua, Dheeru and Elazar, Yanai and Gottumukkala, Ananth and others},
  booktitle={Findings of the Association for Computational Linguistics: EMNLP 2020},
  pages={1307--1323},
  year={2020}
}

@article{hu2021lora,
  title={{LoRA}: Low-rank adaptation of large language models},
  author={Hu, Edward J and Shen, Yelong and Wallis, Phillip and Allen-Zhu, Zeyuan and Li, Yuanzhi and Wang, Shean and Wang, Lu and Chen, Weizhu},
  journal={arXiv preprint arXiv:2106.09685},
  year={2021}
}

@inproceedings{jacovi2020towards,
  title={Towards faithfully interpretable {NLP} systems: How should we define and evaluate faithfulness?},
  author={Jacovi, Alon and Goldberg, Yoav},
  booktitle={Proceedings of the 58th annual meeting of the association for computational linguistics},
  pages={4198--4205},
  year={2020}
}

@article{kaushik2019learning,
  title={Learning the difference that makes a difference with counterfactually-augmented data},
  author={Kaushik, Divyansh and Hovy, Eduard and Lipton, Zachary C},
  journal={arXiv preprint arXiv:1909.12434},
  year={2019}
}

@inproceedings{liu2025visual,
  title={{Visual-RFT}: Visual reinforcement fine-tuning},
  author={Liu, Ziyu and Sun, Zeyi and Zang, Yuhang and Dong, Xiaoyi and Cao, Yuhang and Duan, Haodong and Lin, Dahua and Wang, Jiaqi},
  booktitle={2025 IEEE/CVF International Conference on Computer Vision (ICCV)},
  pages={2034--2044},
  year={2025},
  organization={IEEE}
}

@inproceedings{rennie2017self,
  title={Self-critical sequence training for image captioning},
  author={Rennie, Steven J and Marcheret, Etienne and Mroueh, Youssef and Ross, Jerret and Goel, Vaibhava},
  booktitle={2017 IEEE conference on computer vision and pattern recognition (CVPR)},
  pages={1179--1195},
  year={2017},
  organization={IEEE}
}

@article{shao2024deepseekmath,
  title={{DeepSeekMath}: Pushing the limits of mathematical reasoning in open language models},
  author={Shao, Zhihong and Wang, Peiyi and Zhu, Qihao and Xu, Runxin and Song, Junxiao and Bi, Xiao and Zhang, Haowei and Zhang, Mingchuan and Li, YK and Wu, Yang and others},
  journal={arXiv preprint arXiv:2402.03300},
  year={2024}
}

@article{turpin2023language,
  title={Language models don't always say what they think: Unfaithful explanations in chain-of-thought prompting},
  author={Turpin, Miles and Michael, Julian and Perez, Ethan and Bowman, Samuel},
  journal={Advances in Neural Information Processing Systems},
  volume={36},
  pages={74952--74965},
  year={2023}
}

@article{williams1992simple,
  title={Simple statistical gradient-following algorithms for connectionist reinforcement learning},
  author={Williams, Ronald J},
  journal={Machine learning},
  volume={8},
  number={3},
  pages={229--256},
  year={1992},
  publisher={Springer}
}

@article{bai2025qwen3,
  title={{Qwen3-VL} technical report},
  author={Bai, Shuai and Cai, Yuxuan and Chen, Ruizhe and Chen, Keqin and Chen, Xionghui and Cheng, Zesen and Deng, Lianghao and Ding, Wei and Gao, Chang and Ge, Chunjiang and others},
  journal={arXiv preprint arXiv:2511.21631},
  year={2025}
}

@article{team2026qwen3,
  title={{Qwen3.5-Omni} technical report},
  author={Team, Qwen},
  journal={arXiv preprint arXiv:2604.15804},
  year={2026}
}

@article{boyer2016obitools,
  title={{obitools}: A unix-inspired software package for {DNA} metabarcoding},
  author={Boyer, Fr{\'e}d{\'e}ric and Mercier, C{\'e}line and Bonin, Aur{\'e}lie and Le Bras, Yvan and Taberlet, Pierre and Coissac, Eric},
  journal={Molecular ecology resources},
  volume={16},
  number={1},
  pages={176--182},
  year={2016},
  publisher={Wiley Online Library}
}

@inproceedings{chen2020counterfactual,
  title={Counterfactual samples synthesizing for robust visual question answering},
  author={Chen, Long and Yan, Xin and Xiao, Jun and Zhang, Hanwang and Pu, Shiliang and Zhuang, Yueting},
  booktitle={2020 IEEE/CVF Conference on Computer Vision and Pattern Recognition (CVPR)},
  pages={10797--10806},
  year={2020},
  organization={IEEE}
}

@inproceedings{danish2025geobench,
  title={{GEOBench-VLM}: Benchmarking vision-language models for geospatial tasks},
  author={Danish, Muhammad and Munir, Muhammad Akhtar and Shah, Syed Roshaan Ali and Kuckreja, Kartik and Khan, Fahad Shahbaz and Fraccaro, Paolo and Lacoste, Alexandre and Khan, Salman},
  booktitle={Proceedings of the IEEE/CVF International Conference on Computer Vision},
  pages={7132--7142},
  year={2025}
}

@article{deiner2017environmental,
  title={Environmental {DNA} metabarcoding: Transforming how we survey animal and plant communities},
  author={Deiner, Kristy and Bik, Holly M and M{\"a}chler, Elvira and Seymour, Mathew and Lacoursi{\`e}re-Roussel, Ana{\"\i}s and Altermatt, Florian and Creer, Simon and Bista, Iliana and Lodge, David M and De Vere, Natasha and others},
  journal={Molecular ecology},
  volume={26},
  number={21},
  pages={5872--5895},
  year={2017},
  publisher={Wiley Online Library}
}

@article{deyoung2020benchmark,
  title={A benchmark to evaluate rationalized {NLP} models},
  author={Deyoung, J and Jain, S and Lehman, E and Rajani, N and Socher, R and Wallace, B},
  journal={Computation and Language},
  year={2020}
}

@article{drusch2012sentinel,
  title={{Sentinel-2}: {ESA}'s optical high-resolution mission for {GMES} operational services},
  author={Drusch, Matthias and Del Bello, Umberto and Carlier, S{\'e}bastien and Colin, Olivier and Fernandez, Veronica and Gascon, Ferran and Hoersch, Bianca and Isola, Claudia and Laberinti, Paolo and Martimort, Philippe and others},
  journal={Remote sensing of Environment},
  volume={120},
  pages={25--36},
  year={2012},
  publisher={Elsevier}
}

@article{azmin2026evaluation,
  title={Evaluation of {Global Digital Elevation Model} ({GDEM}) over {Peninsular}},
  author={Azmin, NSHN and Pa'suya, MF and Din, AH Md and Samad, AM and Nyoka, CJ and Zamri, ANM and Othman, NA and others},
  journal={International Journal of Geoinformatics},
  volume={22},
  number={2},
  pages={17--33},
  year={2026}
}

@article{otegui2013content,
  title={Content assessment of the primary biodiversity data published through {GBIF} network: status, challenges and potentials},
  author={Otegui, Javier},
  journal={Biodiversity Informatics},
  year={2013}
}

@article{gharaee2024bioscan,
  title={{BIOSCAN-5M}: A multimodal dataset for insect biodiversity},
  author={Gharaee, Zahra and Lowe, Scott C and Gong, ZeMing and Arias, Pablo M and Pellegrino, Nicholas and Wang, Austin T and Haurum, Joakim B and Zarubiieva, Iuliia and Kari, Lila and Steinke, Dirk and others},
  journal={Advances in Neural Information Processing Systems},
  volume={37},
  pages={36285--36313},
  year={2024}
}

@inproceedings{goyal2017making,
  title={Making the {V} in {VQA} matter: Elevating the role of image understanding in visual question answering},
  author={Goyal, Yash and Khot, Tejas and Summers-Stay, Douglas and Batra, Dhruv and Parikh, Devi},
  booktitle={Proceedings of the IEEE conference on computer vision and pattern recognition},
  pages={6904--6913},
  year={2017}
}

@article{grill2019mapping,
  title={Mapping the world's free-flowing rivers},
  author={Grill, G{\"u}nther and Lehner, Bernhard and Thieme, Michele and Geenen, Bernhard and Tickner, David and Antonelli, Florence and Babu, Suresh and Borrelli, Pasquale and Cheng, Lunying and Crochetiere, Hugo and others},
  journal={Nature},
  volume={569},
  number={7755},
  pages={215--221},
  year={2019},
  publisher={Nature Publishing Group UK, London}
}

@misc{list2004iucn,
  title={The {IUCN} {Red List} of threatened species},
  author={{IUCN}},
  howpublished={\url{https://www.iucnredlist.org}},
  year={2004}
}

@inproceedings{johnson2017clevr,
  title={{CLEVR}: A diagnostic dataset for compositional language and elementary visual reasoning},
  author={Johnson, Justin and Hariharan, Bharath and Van Der Maaten, Laurens and Fei-Fei, Li and Lawrence Zitnick, C and Girshick, Ross},
  booktitle={Proceedings of the IEEE conference on computer vision and pattern recognition},
  pages={2901--2910},
  year={2017}
}

@article{kang2018dataset,
  title={Dataset on the distribution location and biological traits of freshwater fishes in the {Yangtze River Basin}},
  author={Kang, Bin and Huang, Xiaoxia and Yan, Yunzhi and Yan, Yunrong and Lin, Hungdu},
  journal={Data in brief},
  volume={21},
  pages={1066},
  year={2018}
}

@inproceedings{karra2021global,
  title={Global land use/land cover with {Sentinel 2} and deep learning},
  author={Karra, Krishna and Kontgis, Caitlin and Statman-Weil, Zoe and Mazzariello, Joseph C and Mathis, Mark and Brumby, Steven P},
  booktitle={2021 IEEE international geoscience and remote sensing symposium IGARSS},
  pages={4704--4707},
  year={2021},
  organization={IEEE}
}

@article{lehner2013global,
  title={Global river hydrography and network routing: baseline data and new approaches to study the world's large river systems},
  author={Lehner, Bernhard and Grill, G{\"u}nther},
  journal={Hydrological Processes},
  volume={27},
  number={15},
  pages={2171--2186},
  year={2013},
  publisher={Wiley Online Library}
}

@article{li2024vrsbench,
  title={{VRSBench}: A versatile vision-language benchmark dataset for remote sensing image understanding},
  author={Li, Xiang and Ding, Jian and Elhoseiny, Mohamed},
  journal={Advances in Neural Information Processing Systems},
  volume={37},
  pages={3229--3242},
  year={2024}
}

@article{lin2019global,
  title={Global reconstruction of naturalized river flows at 2.94 million reaches},
  author={Lin, Peirong and Pan, Ming and Beck, Hylke E and Yang, Yuan and Yamazaki, Dai and Frasson, Renato and David, C{\'e}dric H and Durand, Michael and Pavelsky, Tamlin M and Allen, George H and others},
  journal={Water resources research},
  volume={55},
  number={8},
  pages={6499--6516},
  year={2019},
  publisher={Wiley Online Library}
}

@article{liu2023visual,
  title={Visual instruction tuning},
  author={Liu, Haotian and Li, Chunyuan and Wu, Qingyang and Lee, Yong Jae},
  journal={Advances in neural information processing systems},
  volume={36},
  pages={34892--34916},
  year={2023}
}

@inproceedings{liu2024mmbench,
  title={{MMBench}: Is your multi-modal model an all-around player?},
  author={Liu, Yuan and Duan, Haodong and Zhang, Yuanhan and Li, Bo and Zhang, Songyang and Zhao, Wangbo and Yuan, Yike and Wang, Jiaqi and He, Conghui and Liu, Ziwei and others},
  booktitle={European conference on computer vision},
  pages={216--233},
  year={2024},
  organization={Springer}
}

@article{lobry2020rsvqa,
  title={{RSVQA}: Visual question answering for remote sensing data},
  author={Lobry, Sylvain and Marcos, Diego and Murray, Jesse and Tuia, Devis},
  journal={IEEE Transactions on Geoscience and Remote Sensing},
  volume={58},
  number={12},
  pages={8555--8566},
  year={2020},
  publisher={IEEE}
}

@article{mahe2015swarm,
  title={{Swarm} v2: highly-scalable and high-resolution amplicon clustering},
  author={Mah{\'e}, Fr{\'e}d{\'e}ric and Rognes, Torbj{\o}rn and Quince, Christopher and De Vargas, Colomban and Dunthorn, Micah},
  journal={PeerJ},
  volume={3},
  pages={e1420},
  year={2015},
  publisher={PeerJ Inc.}
}

@article{maruf2024vlm4bio,
  title={{VLM4Bio}: A benchmark dataset to evaluate pretrained vision-language models for trait discovery from biological images},
  author={Maruf, M and Daw, Arka and Mehrab, Kazi S and Manogaran, Harish B and Neog, Abhilash and Sawhney, Medha and Khurana, Mridul and Balhoff, James P and Bak{\i}{\c{s}}, Yasin and Altintas, Bahadir and others},
  journal={Advances in Neural Information Processing Systems},
  volume={37},
  pages={131035--131071},
  year={2024}
}

@article{mulligan2020goodd,
  title={{GOODD}, a global dataset of more than 38,000 georeferenced dams},
  author={Mulligan, Mark and Van Soesbergen, Arnout and S{\'a}enz, Leonardo},
  journal={Scientific Data},
  volume={7},
  number={1},
  pages={31},
  year={2020},
  publisher={Nature Publishing Group UK, London}
}

@article{pagad2018introducing,
  title={Introducing the global register of introduced and invasive species},
  author={Pagad, Shyama and Genovesi, Piero and Carnevali, Lucilla and Schigel, Dmitry and McGeoch, Melodie A},
  journal={Scientific data},
  volume={5},
  number={1},
  pages={170202},
  year={2018},
  publisher={Nature Publishing Group}
}

@article{pekel2016high,
  title={High-resolution mapping of global surface water and its long-term changes},
  author={Pekel, Jean-Fran{\c{c}}ois and Cottam, Andrew and Gorelick, Noel and Belward, Alan S},
  journal={Nature},
  volume={540},
  number={7633},
  pages={418--422},
  year={2016},
  publisher={Nature Publishing Group UK, London}
}

@article{reid2019emerging,
  title={Emerging threats and persistent conservation challenges for freshwater biodiversity},
  author={Reid, Andrea J and Carlson, Andrew K and Creed, Irena F and Eliason, Erika J and Gell, Peter A and Johnson, Pieter TJ and Kidd, Karen A and MacCormack, Tyson J and Olden, Julian D and Ormerod, Steve J and others},
  journal={Biological reviews},
  volume={94},
  number={3},
  pages={849--873},
  year={2019},
  publisher={Wiley Online Library}
}

@article{rognes2016vsearch,
  title={{VSEARCH}: a versatile open source tool for metagenomics},
  author={Rognes, Torbj{\o}rn and Flouri, Tom{\'a}{\v{s}} and Nichols, Ben and Quince, Christopher and Mah{\'e}, Fr{\'e}d{\'e}ric},
  journal={PeerJ},
  volume={4},
  pages={e2584},
  year={2016},
  publisher={PeerJ Inc.}
}

@inproceedings{sastry2025taxabind,
  title={{TaxaBind}: A unified embedding space for ecological applications},
  author={Sastry, Srikumar and Khanal, Subash and Dhakal, Aayush and Ahmad, Adeel and Jacobs, Nathan},
  booktitle={2025 IEEE/CVF Winter Conference on Applications of Computer Vision (WACV)},
  pages={1765--1774},
  year={2025},
  organization={IEEE}
}

@inproceedings{stevens2024bioclip,
  title={{BioCLIP}: A vision foundation model for the tree of life},
  author={Stevens, Samuel and Wu, Jiaman and Thompson, Matthew J and Campolongo, Elizabeth G and Song, Chan Hee and Carlyn, David Edward and Dong, Li and Dahdul, Wasila M and Stewart, Charles and Berger-Wolf, Tanya and others},
  booktitle={2024 IEEE/CVF Conference on Computer Vision and Pattern Recognition (CVPR)},
  pages={19412--19424},
  year={2024},
  organization={IEEE}
}

@book{taberlet2018environmental,
  title={Environmental {DNA}: For biodiversity research and monitoring},
  author={Taberlet, Pierre and Bonin, Aur{\'e}lie and Zinger, Lucie and Coissac, Eric},
  year={2018},
  publisher={Oxford University Press}
}

@article{zhang2026spatiotemporal,
  title={Spatiotemporal Prediction of River Fish Biodiversity by Multimodal Deep Learning of {eDNA} and Satellite Imagery},
  author={Zhang, Song and Zhang, Xiaowei and Zhong, Wenjun and Wang, Yifan and Zong, Shuo and Pellissier, Loïc},
  journal={Environmental Science \& Technology},
  volume={60},
  number={32},
  pages={22641--22652},
  year={2026},
  publisher={ACS Publications}
}

@article{teng2023satbird,
  title={{SatBird}: a dataset for bird species distribution modeling using remote sensing and citizen science data},
  author={Teng, M{\'e}lisande and Elmustafa, Amna and Akera, Benjamin and Bengio, Yoshua and Radi, Hager and Larochelle, Hugo and Rolnick, David},
  journal={Advances in Neural Information Processing Systems},
  volume={36},
  pages={75925--75950},
  year={2023}
}

@article{vendrow2024inquire,
  title={{INQUIRE}: A natural world text-to-image retrieval benchmark},
  author={Vendrow, Edward and Pantazis, Omiros and Shepard, Alexander and Brostow, Gabriel and Jones, Kate E and Mac Aodha, Oisin and Beery, Sara and Van Horn, Grant},
  journal={Advances in Neural Information Processing Systems},
  volume={37},
  pages={126500--126514},
  year={2024}
}

@article{wang2021geodar,
  title={{GeoDAR}: Georeferenced global dam and reservoir dataset for bridging attributes and geolocations},
  author={Wang, Jida and Walter, Blake A and Yao, Fangfang and Song, Chunqiao and Ding, Meng and Maroof, Abu S and Zhu, Jingying and Fan, Chenyu and Xin, Aote and McAlister, Jordan M and others},
  journal={Earth System Science Data Discussions},
  volume={2021},
  pages={1--52},
  year={2021},
  publisher={G{\"o}ttingen, Germany}
}

@article{xu2006modification,
  title={Modification of normalised difference water index ({NDWI}) to enhance open water features in remotely sensed imagery},
  author={Xu, Hanqiu},
  journal={International journal of remote sensing},
  volume={27},
  number={14},
  pages={3025--3033},
  year={2006},
  publisher={Taylor \& Francis}
}

@inproceedings{yue2024mmmu,
  title={{MMMU}: A massive multi-discipline multimodal understanding and reasoning benchmark for expert {AGI}},
  author={Yue, Xiang and Ni, Yuansheng and Zhang, Kai and Zheng, Tianyu and Liu, Ruoqi and Zhang, Ge and Stevens, Samuel and Jiang, Dongfu and Ren, Weiming and Sun, Yuxuan and others},
  booktitle={Proceedings of the IEEE/CVF conference on computer vision and pattern recognition},
  pages={9556--9567},
  year={2024}
}

@article{zhang2023global,
  title={{Global Dam Tracker}: A database of more than 35,000 dams with location, catchment, and attribute information},
  author={Zhang, Alice Tianbo and Gu, Vincent Xinyi},
  journal={Scientific data},
  volume={10},
  number={1},
  pages={111},
  year={2023},
  publisher={Nature Publishing Group UK, London}
}

@article{chen2026gated,
  title={Gated relational alignment via confidence-based distillation for efficient {VLMs}},
  author={Chen, Yanlong and Habibian, Amirhossein and Benini, Luca and Li, Yawei},
  journal={arXiv preprint arXiv:2601.22709},
  year={2026}
}

@article{zhang2026beyond,
  title={Beyond {GSD-as-Token}: Continuous Scale Conditioning for Remote Sensing {VLMs}},
  author={Zhang, Song and Chen, Yanlong and Li, Yilin and Chen, Yining and Yi, Zili and Zhang, Xiaowei and Li, Yawei},
  journal={arXiv preprint arXiv:2605.07562},
  year={2026}
}

@article{perry2024integrated,
  title={An integrated spatio-temporal view of riverine biodiversity using environmental {DNA} metabarcoding},
  author={Perry, William Bernard and Seymour, Mathew and Orsini, Luisa and J{\^a}ms, Ifan Bryn and Milner, Nigel and Edwards, Fran{\c{c}}ois and Harvey, Rachel and de Bruyn, Mark and Bista, Iliana and Walsh, Kerry and Emmett, Bridget and Blackman, Rosetta and Altermatt, Florian and Lawson Handley, Lori and M{\"a}chler, Elvira and Deiner, Kristy and Bik, Holly M. and Carvalho, Gary and Colbourne, John and Cosby, Bernard Jack and Durance, Isabelle and Creer, Simon},
  journal={Nature communications},
  volume={15},
  number={1},
  pages={4372},
  year={2024},
  publisher={Nature Publishing Group UK, London}
}
}


\clearpage
\setcounter{page}{1}
\renewcommand{\thepage}{S\arabic{page}}
\setcounter{dbltopnumber}{3}
\setcounter{totalnumber}{6}
\renewcommand{\dblfloatpagefraction}{0.75}
\renewcommand{\floatpagefraction}{0.75}
\maketitlesupplementary
\appendix
\setcounter{table}{0}
\renewcommand{\thetable}{A\arabic{table}}

\section{Data processing details}
\label{sec:supp-data}

This section gives the settings behind \cref{sec:data}: the eDNA protocol, the rules for taxonomy and traits, the image selection, and the formula, source and coverage of each environmental field.

\begin{table*}[t]
  \centering
  \small
  \setlength{\tabcolsep}{4pt}
  \begin{tabular}{@{}>{\raggedright\arraybackslash}p{1.9cm}>{\raggedright\arraybackslash}p{4.4cm}>{\raggedright\arraybackslash}p{4.3cm}>{\raggedright\arraybackslash}p{5.0cm}@{}}
    \toprule
    Layer & Source and resolution & Derived variables & Available records \\
    \midrule
    Fish eDNA & 23 field campaigns; 12S rRNA metabarcoding & Taxon read counts, richness and community composition & 3{,}267 samples collected; 3{,}245 community records \\
    River imagery & Sentinel-2 Level-2A~\cite{drusch2012sentinel}; 10\,m analysis grid; $256\times256$ pixels & Spectral indices, channel morphology and riparian vegetation & 3{,}267 patches; width: 3{,}131; sinuosity: 2{,}233; riparian vegetation: 3{,}119 \\
    Land cover & Impact Observatory annual land cover~\cite{karra2021global}; 10\,m & Class proportions in the image patch, riparian zone and 15\,km circular buffer & Patch: 3{,}267; riparian zone: 3{,}119; circular buffer: 3{,}267 \\
    Terrain & Copernicus DEM GLO-30~\cite{azmin2026evaluation}; 30\,m & Elevation, relief, slope and terrain ruggedness & 3{,}267 samples \\
    Water history & JRC Global Surface Water~\cite{pekel2016high}; 30\,m; 1984--2020 & Occurrence, seasonality, recurrence and water extent & Water occurrence: 3{,}267; seasonal water area / maximum water extent: 2{,}610 \\
    River geometry & MERIT-Basins~\cite{lin2019global}, derived from MERIT Hydro & Stream order, reach slope, drainage area and network distances & 3{,}267 matched samples \\
    Discharge and connectivity & HydroRIVERS~\cite{lehner2013global}; global free-flowing rivers assessment~\cite{grill2019mapping} & Long-term mean discharge and connectivity status index (CSI) & Discharge: 3{,}191; CSI: 3{,}033 \\
    Dams & GOODD~\cite{mulligan2020goodd}, GeoDAR~\cite{wang2021geodar} and GDAT~\cite{zhang2023global} & Along-network dam distances and upstream dam counts & 13{,}631 dams after deduplication; upstream counts for 3{,}191 samples \\
    Floodplains & GFPLAIN250m; 250\,m & Floodplain presence, width and cover within 2\,km & 3{,}267 samples \\
    Climate and temperature & ERA5-Land; $0.1^\circ$, daily. Landsat 8/9 surface temperature; 100\,m native thermal resolution & Antecedent runoff, flow class and water temperature & Runoff: 3{,}260; temperature: 3{,}259 \\
    Water optics & Sentinel-2 Level-2A~\cite{drusch2012sentinel} & Turbidity, chlorophyll-a and aquatic vegetation & Turbidity: 1{,}911; chlorophyll-a and aquatic vegetation: 1{,}923 each \\
    Species reference & FishBase; Yangtze fish traits~\cite{kang2018dataset}; IUCN Red List~\cite{list2004iucn}; national protection list; GRIIS~\cite{pagad2018introducing} & Ecological traits, threat category, protection class, alien and invasive status & 578 fish taxa; 17 trait fields; per-trait coverage in \cref{tab:supp-traits} \\
    \bottomrule
  \end{tabular}
  \caption{Data sources and available records in \bench. Sample counts refer to the 3{,}267 sampling events; taxon and dam counts are stated separately. Counts are for the named variables. Land-cover counts refer to records with class proportions. Acquisition dates, reference periods and land-cover years are retained separately.}
  \label{tab:sources}
\end{table*}

\subsection{eDNA protocol}
\label{sec:supp-edna}

At each site we filtered three replicates of 1\,L of surface water through 0.45\,$\mu$m mixed cellulose membranes and stored the membranes at $-20\,^\circ$C until extraction.
We cleaned the equipment with 10\% bleach between samples and filtered 1\,L of double-distilled water at each site as a blank control.
DNA was extracted from all membranes, blanks included, with the DNeasy Blood \& Tissue Kit (Qiagen).
We amplified the 12S rRNA fragment with the Tele02 primers~\cite{taberlet2018environmental}, 5$'$-AAACTCGTGCCAGCCACC-3$'$ and 5$'$-GGGTATCTAATCCCAGTTTG-3$'$.
The purified products were pooled in equal volumes and sequenced on an Illumina MiSeq with paired-end reads of 150 or 300\,bp.

We merged the paired reads with VSEARCH~\cite{rognes2016vsearch} and assigned them to samples by their barcodes.
Primers were trimmed with Cutadapt at a maximum error rate of 0.1.
The sequences were dereplicated with read counts retained and clustered into molecular OTUs with SWARM~\cite{mahe2015swarm} at a local clustering threshold of one nucleotide ($d=1$); chimeras were removed with the de novo UCHIME search of VSEARCH.
Each OTU was assigned with ecotag from OBITools~\cite{boyer2016obitools}, a lowest-common-ancestor method, against a fish reference database built from the sequences and taxonomy of NCBI.

Sequence files accompany 1{,}334 of the 3{,}267 samples: the retained sequence set for 513 samples, and one representative sequence per detected taxon for 821 samples.
A detection establishes presence at the sampling event; no question treats a taxon that is missing from a sample as absent from the reach.

\subsection{Taxonomy, traits and conservation status}
\label{sec:supp-taxa}

The campaign tables report 615 taxon names.
The GBIF species-match service resolves 566 of them, 13 after a spelling correction, and 15 of the resolved names are not fish (ten birds, three mammals, one amphibian and one turtle).
The 49 names without a match are morphospecies such as \emph{Opsariichthys} sp.
We keep them as genus-level units, together with the ten names that GBIF resolves only to genus.
After synonyms are merged, 578 units remain.

A trait value has high confidence when it maps directly from a structured FishBase field, medium confidence when it comes from the Yangtze trait table~\cite{kang2018dataset}, from a modelled FishBase estimate or from a documented derivation from another trait, and low confidence when it is extrapolated to a genus-level unit from the species of that genus.
\Cref{tab:supp-traits} reports the known and unknown counts, coverage and confidence levels for each trait.
Pollution tolerance and riparian dependence are reserved fields; no question uses them.
As a cross-check, we re-derived flow preference, migration type and trophic guild for a random 10\% of the taxa (58) from the Yangtze table, which is independent of FishBase.
Twenty of the 33 comparable values agree, and 11 of the 13 differences concern trophic guild, where the Yangtze table more often reports herbivores and omnivores.
Trait cards carry the stored value with its source, and every reference answer is computed from the cards shown to the model, so references are exact with respect to the supplied evidence.

\begin{table*}[t]
  \centering
  \small
  \setlength{\tabcolsep}{4pt}
  \begin{tabular}{@{}lrrrrrr@{}}
    \toprule
    Trait & Known & Coverage (\%) & Unknown & High & Medium & Low \\
    \midrule
    Trophic guild & 567 & 98.1 & 11 & 188 & 322 & 57 \\
    Water-column position & 567 & 98.1 & 11 & 503 & 7 & 57 \\
    Maximum body length & 567 & 98.1 & 11 & 490 & 20 & 57 \\
    Temperature preference & 565 & 97.8 & 13 & 501 & 7 & 57 \\
    Freshwater type & 560 & 96.9 & 18 & 503 & 0 & 57 \\
    Native range & 546 & 94.5 & 32 & 448 & 41 & 57 \\
    Preferred habitat & 398 & 68.9 & 180 & 199 & 146 & 53 \\
    Flow preference & 359 & 62.1 & 219 & 153 & 155 & 51 \\
    Feeding type & 202 & 34.9 & 376 & 170 & 0 & 32 \\
    Spawning habitat & 161 & 27.9 & 417 & 129 & 0 & 32 \\
    Migration type & 131 & 22.7 & 447 & 107 & 0 & 24 \\
    Connectivity dependence & 131 & 22.7 & 447 & 0 & 107 & 24 \\
    Substrate preference & 81 & 14.0 & 497 & 33 & 28 & 20 \\
    Oxygen sensitivity & 34 & 5.9 & 544 & 21 & 10 & 3 \\
    Floodplain dependence & 29 & 5.0 & 549 & 0 & 29 & 0 \\
    Pollution tolerance & 0 & 0.0 & 578 & 0 & 0 & 0 \\
    Riparian dependence & 0 & 0.0 & 578 & 0 & 0 & 0 \\
    \bottomrule
  \end{tabular}
  \caption{Coverage of all 17 trait fields across 578 fish taxa. Known values exclude missing entries and the stored \texttt{unknown} category. High, medium and low are counts of assigned values at each recorded confidence level and sum to the known count in each row.}
  \label{tab:supp-traits}
\end{table*}

IUCN categories are available for 529 units.
Of these, 42 are threatened (9 critically endangered, 15 endangered and 18 vulnerable), 24 are near threatened, 308 are of least concern, 57 are data deficient and 98 are not evaluated.
Seventeen taxa are on the 2021 national list, all in Class~II.
The GRIIS checklist for China lists 27 of the taxa as alien and 7 of these as invasive.
GRIIS marks a species as alien when it is alien anywhere in China, so we combine it with the FishBase country status to judge whether a taxon is native to the study basins.
\emph{Pseudorasbora parva} is native to the eastern basins and introduced elsewhere in China, and we label it invasive in part of the region.

Frequency of occurrence is computed over the 3{,}357 non-empty samples in the underlying community dataset, rather than only the 3{,}267 samples paired with environmental data; 265 taxa fall below the 1\% threshold.
Repeated sampling occasions are counted separately, so this quantity is a sample detection frequency rather than the proportion of distinct sites occupied.
The 1\% threshold is a fixed convention of the benchmark.
We also store a four-level tier: at most 5 samples, below 1\%, 1 to 5\%, and 5\% or more.
Within a sample, a taxon is classified as having low relative read abundance when it holds less than 0.1\% of the fish reads.
The aggregate count of taxa of conservation concern combines IUCN categories VU, EN and CR with national protection status; IUCN status and national protection are also retained separately.
Eight IUCN-threatened taxa with detection frequencies above 5\% are flagged for taxonomic review.
The flagged taxa remain in the community matrix, taxon richness and the unfiltered conservation count.
A separate count excludes them for biodiversity scoring; the two counts differ in 2{,}741 samples.
The 79 samples with five or fewer taxa are flagged and kept in the dataset.

\subsection{Image selection and image features}
\label{sec:supp-image}

A candidate patch is rated excellent when it has at most 5\% cloud and at least 95\% valid pixels, and acceptable up to 20\% cloud with at least 80\% valid pixels.
We examine a median of six candidate scenes per sample.
When no patch is excellent, the search window grows from 30 days to 60, 90, 180 and 365 days and then to several years.
We flag 217 patches as hazy, where the mean blue reflectance exceeds 0.15 and the range of NDVI between its 5th and 95th percentiles is below 0.25.
The image is treated as unreliable for these patches and for the nine patches that are not matched in time.
Patches acquired more than 45 days from sampling (382) are marked as a possible season mismatch.
The maps used for the patch and riparian zone match the image year except for 731 images acquired in 2024, for which the 2023 map was used.
At the 15\,km scale, 24 additional records use the 2021 map for imagery acquired in 2018--2020, and one uses the 2022 map for a 2021 image.
The year used at each scale is retained in the feature table.

Water is the set of pixels with $\mathrm{MNDWI}>0$~\cite{xu2006modification} on the 10\,m analysis grid.
The smallest stored width is 20\,m, two pixels of the analysis grid.
The ratio of the area of the largest connected water body to total water area is stored in the field \texttt{river\_surface\_continuity}.
Channel widths are approximated by twice the Euclidean distance from channel-skeleton pixels to the nearest non-water pixels.
Sinuosity is the length of the main channel path divided by the straight distance between its ends, and we report it for the 2{,}233 patches in which the estimate is graded as reliable.

Bank features are measured in the riparian zone along both banks inside the patch, and a pixel of this zone counts as vegetated when its NDVI is at least 0.3.
Fragmentation is the number of separate vegetated segments per kilometre of bank.
Landscape land-cover proportions are computed within a circular buffer of 15\,km radius centred on the sampling site, separately from the riparian zone used for bank features.

Field protocols for river habitat score three signs of bank modification: artificial structures and land at the bank, a straightened river course, and the loss of riparian cover.
We combine the corresponding image-derived variables in a weighted score for bank modification,
\begin{equation}
  B = 0.4\,A + 0.3\,S + 0.3\,V,
  \label{eq:bmi}
\end{equation}
where each term lies between 0 and 1:
\begin{equation}
  \begin{aligned}
    A &= \min\bigl(1,\ (b+0.5\,e)/0.5\bigr),\\
    S &= \min\bigl(1,\ \max\bigl(0,\ (s-0.85)/0.15\bigr)\bigr),\\
    V &= \min\bigl(1,\ \max\bigl(0,\ 1-v/0.6\bigr)\bigr).
  \end{aligned}
  \label{eq:bmi-terms}
\end{equation}
Here $b$ and $e$ are the built-up and bare-ground proportions of the riparian zone, $s$ is bank-line straightness (1 for a straight line), and $v$ is vegetation cover, all expressed on $[0,1]$.
The weights and thresholds are defined for this benchmark.
Artificial cover $A$ counts bare ground at half the weight of built-up land and saturates when this weighted proportion reaches one half.
Straightening $S$ starts at a straightness of 0.85, and vegetation loss $V$ starts when less than 60\% of this zone is vegetated.
The weights sum to one, bounding $B$ between 0 and 1; a larger score indicates more artificial land cover, greater bank straightness or lower vegetation cover under these rules.
In the 50 samples for which $s$ is undefined we drop $S$ and rescale the other two weights to sum to one.
We class $B$ as low below 0.35, moderate from 0.35 to 0.60 and high above 0.60.
A heuristic marks a possible barrier where the channel narrows abruptly or is interrupted by a gap shorter than 60\,m.
It fires on 1{,}566 patches; these detections are stored as low-confidence flags, and no question uses them.

Two additional quantities summarise the surface-water record~\cite{pekel2016high} and land cover.
The ratio of seasonal water area to maximum water extent is defined where the maximum extent covers at least 0.5\% of the patch (2{,}610 samples).
We also sum the seasonal-water proportion from JRC Global Surface Water and the flooded-vegetation proportion from the land-cover map, with both expressed on $[0,1]$.
The existing fields \texttt{floodplain\_connectivity\_index} and \texttt{wetland\_connectivity\_index} store these two quantities, respectively.
Both quantities summarise water extent and land cover.
We also store the elevation range of the patch divided by its mean elevation.

\subsection{River network and dams}
\label{sec:supp-network}

We measure the distance from each site to its MERIT-Basins reach in a local azimuthal equidistant projection.
From the matched reach we follow the downstream links to the outlet and the upstream links to the headwaters.
This traversal gives the distance to the nearest confluence in each direction and a flag for a confluence within 0.5\,km (489 samples).
It also gives the total length of all reaches upstream of the site (median 338\,km) and the longest upstream flow path.
On HydroRIVERS, 3{,}191 samples are matched to a reach, at a median distance of 122\,m, and the other 76 have no discharge or dam fields.

The three dam inventories hold 15{,}219 records inside the bounding box of the study area: 8{,}903 in GOODD~\cite{mulligan2020goodd}, 4{,}959 in GeoDAR~\cite{wang2021geodar} and 1{,}357 in GDAT~\cite{zhang2023global}.
We cluster records that lie within 500\,m of each other and keep one record per cluster, preferring GDAT, then GeoDAR, then GOODD, which leaves 13{,}631 dams.
The 10{,}229 dams within 1\,km of the network are routed along it, and distances to dams are measured along the channel.
All three inventories record large dams.

The GFPLAIN250m floodplain map describes geomorphological conditions relevant to lateral connectivity.
The stored classification distinguishes sites outside the mapped floodplain from those inside it; outside sites carry the existing category \texttt{disconnected\_confined}.
Inside the floodplain, widths below 1\,km are classified as narrow, and widths of at least 5\,km as broad only when floodplain cover within 2\,km is at least 50\%; the remaining sites are classified as moderate.
These classes describe mapped floodplain extent.

The 442 groups used for dataset splitting are spatial clusters constructed by single-linkage clustering at 25\,km, not delineated drainage basins.
They are distinct from the river-network attributes and from the 1{,}300 groups of repeated samples at the same site.

\subsection{Flow, hydraulics and water optics}
\label{sec:supp-flow}

These auxiliary covariates accompany the release; no question family depends on them.

The 30-day antecedent runoff of a sample (ERA5-Land, $0.1^\circ$, daily) is ranked against the same window in each of the 20 years from 2001 to 2020.
A percentile below 10 is classed as low flow, 10 to 30 as below normal, 30 to 70 as normal, 70 to 90 as above normal, and 90 or more as high.
Scaling the long-term mean discharge by the ratio of the antecedent runoff to its 20-year mean gives a reanalysis-based estimate of discharge at the sampling date.

Mean velocity $v$ and depth $d$ use the power-law form of downstream hydraulic geometry, $v=aQ^{b}$ and $d=cQ^{f}$, with $Q$ the long-term mean discharge in m$^3$\,s$^{-1}$, $b=0.10$, $f=0.40$, $a=0.30$ and $c=0.34$.
Stored bounds have the form $\hat{x}\,10^{\pm1.96\sigma}$ with $\log_{10}$ standard deviations of 0.17 for velocity and 0.15 for depth.
The channel slope $S$ is sampled from the MERIT DEM 1\,km upstream and downstream of the site along the reach (median 0.0011); for the 1{,}024 lowland samples in which the DEM resolves no drop, a slope of $10^{-5}$ is substituted and the sediment estimate is flagged.
Under a wide-channel, uniform-flow approximation the Shields criterion gives the critical grain diameter for incipient motion, $D=dS/(1.65\,\theta_c)$, with sediment relative density 2.65 and $\theta_c=0.045$.
The diameter is classed on the Wentworth scale: silt and clay below 0.063\,mm, sand from 0.063 to 2\,mm, gravel from 2 to 64\,mm, cobbles from 64 to 256\,mm, and boulders at 256\,mm and above.
The feature table names the last two classes \texttt{boulder\_cobble} and \texttt{bedrock}; the latter holds 365 records.

Water-optical fields are computed in Google Earth Engine on the least cloudy Sentinel-2 scene within 15 days of sampling, with the same water rule ($\mathrm{MNDWI}>0$).
A sample is processed when at least 30 water pixels lie within 1\,km of the site and the channel is at least 30\,m wide, which holds for 1{,}923 samples.
Local river width is twice the largest Euclidean distance from a water pixel to the nearest non-water pixel within 150\,m of the site.
Turbidity follows the single-band relationship $T=A\rho/(1-\rho/C)$ of Nechad \etal, with red reflectance $\rho$ and the Sentinel-2 coefficients $A=610.94$\,FNU and $C=0.2324$.
Chlorophyll-a follows the normalised difference chlorophyll index, $\mathrm{Chl}=14.039+86.115\,N+194.325\,N^{2}$, where $N$ is the normalised difference of the 705\,nm and 665\,nm bands.
Aquatic vegetation is the proportion of water pixels with $\mathrm{NDVI}>0.2$.
Water surface temperature is the mean Landsat 8/9 surface temperature over the water pixels for the 1{,}282 samples with a valid retrieval and a channel at least 60\,m wide; the other 1{,}977 samples use the linear air--water relation $T_w=\max(0,\,5.0+0.75\,\overline{T}_{a,7\mathrm{d}})$ with the 7-day mean 2\,m air temperature from ERA5-Land.
Bank naturalness is the proportion of built-up land and cropland in a 100\,m buffer on both banks in the ESA WorldCover map: below 10\% is natural, 10 to 30\% semi-natural, 30 to 60\% modified, and 60\% or more heavily modified.

\Cref{tab:supp-fields} reports data availability and acquisition methods for the environmental variables.

\begin{table*}[t]
  \centering
  \small
  \setlength{\tabcolsep}{4pt}
  \begin{tabular}{@{}lrrrrr@{}}
    \toprule
    Variable & Dataset & Satellite & Inferred & Unavailable & Available (\%) \\
    \midrule
    Floodplain class & 3{,}267 & 0 & 0 & 0 & 3{,}267 (100.0) \\
    Antecedent runoff & 3{,}260 & 0 & 0 & 7 & 3{,}260 (99.8) \\
    Flow class & 0 & 0 & 3{,}260 & 7 & 3{,}260 (99.8) \\
    Water temperature & 0 & 1{,}282 & 1{,}977 & 8 & 3{,}259 (99.8) \\
    Long-term mean discharge & 3{,}191 & 0 & 0 & 76 & 3{,}191 (97.7) \\
    Upstream dam count & 3{,}191 & 0 & 0 & 76 & 3{,}191 (97.7) \\
    Mean flow velocity & 0 & 0 & 3{,}191 & 76 & 3{,}191 (97.7) \\
    Water depth & 0 & 0 & 3{,}191 & 76 & 3{,}191 (97.7) \\
    Critical grain diameter & 0 & 0 & 3{,}191 & 76 & 3{,}191 (97.7) \\
    Grain-size class & 0 & 0 & 3{,}191 & 76 & 3{,}191 (97.7) \\
    Date-matched discharge & 0 & 0 & 3{,}189 & 78 & 3{,}189 (97.6) \\
    Distance to confluence & 3{,}184 & 0 & 0 & 83 & 3{,}184 (97.5) \\
    Bank naturalness & 0 & 3{,}067 & 0 & 200 & 3{,}067 (93.9) \\
    Connectivity status index & 3{,}033 & 0 & 0 & 234 & 3{,}033 (92.8) \\
    Distance to downstream dam & 2{,}530 & 0 & 0 & 737 & 2{,}530 (77.4) \\
    Local river width & 0 & 1{,}923 & 0 & 1{,}344 & 1{,}923 (58.9) \\
    Chlorophyll-a & 0 & 1{,}923 & 0 & 1{,}344 & 1{,}923 (58.9) \\
    Aquatic vegetation & 0 & 1{,}923 & 0 & 1{,}344 & 1{,}923 (58.9) \\
    Turbidity & 0 & 1{,}911 & 0 & 1{,}356 & 1{,}911 (58.5) \\
    Distance to upstream dam & 1{,}904 & 0 & 0 & 1{,}363 & 1{,}904 (58.3) \\
    pH & 0 & 0 & 0 & 3{,}267 & 0 (0.0) \\
    Dissolved oxygen & 0 & 0 & 0 & 3{,}267 & 0 (0.0) \\
    Conductivity & 0 & 0 & 0 & 3{,}267 & 0 (0.0) \\
    Total nitrogen & 0 & 0 & 0 & 3{,}267 & 0 (0.0) \\
    Total phosphorus & 0 & 0 & 0 & 3{,}267 & 0 (0.0) \\
    Weir count & 0 & 0 & 0 & 3{,}267 & 0 (0.0) \\
    Fish-pass presence & 0 & 0 & 0 & 3{,}267 & 0 (0.0) \\
    \bottomrule
  \end{tabular}
  \caption{Availability and acquisition methods for environmental variables across 3{,}267 samples. Dataset: extracted from a public geospatial or reanalysis product. Satellite: retrieved from imagery. Inferred: calculated using hydraulic relations, regression or runoff classification. The three method counts sum to the available count. Percentages use all 3{,}267 samples as the denominator. Missing dam distances include directions with no mapped dam and samples without a network match. Grain-size class refers to the critical-diameter calculation.}
  \label{tab:supp-fields}
\end{table*}

\subsection{Ecological assessment rules}
\label{sec:supp-assessment}

The assessment categories are auxiliary, rule-based descriptors of the source samples, computed from community records and environmental covariates.
Richness is classified using the lower, middle and upper thirds of its percentile distribution.
For samples with the required image features, the dominant-pressure label is the category with the largest of the four stored pressure scores; when this maximum is below 0.5, the label is low visible pressure (243 samples).

The score used to assign biodiversity value is
\begin{equation}
  V_{\mathrm{bio}}=0.40\,\frac{P_r}{100}+0.45\,R(n_{\mathrm{low}})+0.15\,R(n_{\mathrm{concern}}),
  \label{eq:biodiversity-score}
\end{equation}
where $P_r$ is the richness percentile on $[0,100]$, $n_{\mathrm{low}}$ is the number of taxa detected at low frequency, and $n_{\mathrm{concern}}$ is the number of IUCN-threatened or nationally protected taxa after the eight flagged taxa are excluded.
$R$ is the average rank divided by the number of samples with community records, assigning tied counts their average rank.
The score and its lower, middle and upper thirds determine the biodiversity-value categories; the weights are benchmark-specific choices.

Invasion-risk labels follow invasive-taxon counts: zero gives low, one medium, and two or more high.
This rule agrees with all 3{,}245 samples with community records.
The summed relative read abundance of invasive taxa is stored separately; a 10\% read-abundance cutoff is not part of the current labels.
The highest risk is the maximum of the available connectivity-risk, land-use-pressure and invasion-risk categories, ordered low, medium and high.
\Cref{tab:supp-priority} gives the conservation-priority mapping and the observed sample count for each of its 27 combinations. The mapping reproduces all 3{,}098 stored priority labels.

\begin{table*}[t]
  \centering
  \small
  \setlength{\tabcolsep}{4pt}
  \begin{tabular}{@{}llccc@{}}
    \toprule
    Biodiversity value & Habitat integrity & Low risk & Medium risk & High risk \\
    \midrule
    Low & Good & Low (49) & Low (152) & Medium (157) \\
    Low & Moderate & Low (53) & Medium (144) & Medium (194) \\
    Low & Poor & Low (8) & Medium (60) & Medium (216) \\
    Medium & Good & Low (32) & Medium (170) & High (197) \\
    Medium & Moderate & Medium (25) & Medium (119) & High (224) \\
    Medium & Poor & Medium (4) & High (55) & High (195) \\
    High & Good & Medium (16) & High (156) & High (305) \\
    High & Moderate & Medium (7) & High (95) & High (266) \\
    High & Poor & High (2) & High (14) & High (183) \\
    \bottomrule
  \end{tabular}
  \caption{Conservation priority for each combination of biodiversity value, habitat integrity and highest risk. Each cell gives the stored priority category followed by its observed sample count in parentheses. All 27 combinations occur among the 3{,}098 labelled samples: 294 have low priority, 1{,}112 medium priority and 1{,}692 high priority. The remaining 169 samples have no priority label. These categories are defined by the benchmark rules.}
  \label{tab:supp-priority}
\end{table*}

\section{Benchmark construction details}
\label{sec:supp-benchmark}
\setcounter{table}{0}
\renewcommand{\thetable}{B\arabic{table}}
\renewcommand{\theHtable}{B.\arabic{table}}

\subsection{Question families and partitions}
\label{sec:supp-v10-tasks}

\Cref{tab:v10-tasks} specifies the evidence and operation for every question family.
Family identifiers are retained from the generator, including gaps in numbering.
The Species knowledge group is denoted F in the paper and stored as K in the release.
Imagery inputs contain the RGB image and acquisition metadata, with no numerical environmental labels other than date and spatial scale.
Trait and status cards are supplied only in the families that require them.
Unknown or excluded trait values remain unspecified; they are not interpreted as negative evidence.

\begin{table*}[t]
  \centering
  \small
  \setlength{\tabcolsep}{4pt}
  \begin{tabular}{@{}>{\raggedright\arraybackslash}p{2.9cm}>{\raggedright\arraybackslash}p{4.0cm}>{\raggedright\arraybackslash}p{9.3cm}@{}}
    \toprule
    Group & Model input & Question families \\
    \midrule
    A: Imagery (7) & RGB image, acquisition date, image extent and pixel size & A1: dominant riparian land cover; A2: land-cover pattern in the image; A3: channel-width class; A4: open-water proportion; A5: channel sinuosity; A6: riparian vegetation cover; A7: built-up cover near the river. \\
    B: Traits (5) & Species trait cards; sequence-match records for B5 & B1: trophic-guild count; B3: species removal that reduces trait coverage; B4: trait pair for two highlighted species; B5: species retained after applying the stated coverage rule to sequence-match records; B6: count of species marked native. \\
    C: Fusion (3) & Image and fish list, fish list and river record, or acquisition and sampling dates & C1: landscape interpretation and guild count; C2: migratory species and downstream dams within 100\,km; C3: interpretation allowed by the image--sampling time difference. \\
    D: Diversity (9) & Species lists, status cards, occurrence frequencies and relative read abundances & D1: threatened-species count; D2: threatened detections flagged by an occurrence-frequency rule; D3: comparison of two samples; D4: species below the stated occurrence-frequency threshold; D5: species shared by two lists; D6: taxonomic-family count; D7: species with the largest relative read abundance; D8: species below a relative-read-abundance threshold; D9: dominance class based on relative read abundance. \\
    E: River network (2) & River-network record & E1: connectivity status (CSI $\geq95$) combined with an upstream dam within 50\,km; E2: reach type from stream order, drainage area and valley slope. \\
    F: Species knowledge (5) & Species names without trait or status cards & F1: species introduced to China; F3: marine or brackish-water species; F4: the four major Chinese carps; F5: species reaching 1\,m in length; F6: diadromous species. \\
    \bottomrule
  \end{tabular}
  \caption{The 31 question families in six task groups. Each question has four options and one reference answer. Input requirements distinguish image-dependent questions from questions answerable using records or species knowledge alone.}
  \label{tab:v10-tasks}
\end{table*}

The fixed source partition contains 2{,}286 training, 327 validation and 654 test samples.
After question eligibility and balancing, 2{,}285, 326 and 654 samples, respectively, contribute at least one question (\cref{tab:v10-splits}).
These counts refer to sampling events, including repeated visits, rather than distinct physical sites.
Spatial-group and sampling-site identifiers are disjoint across the partitions.
The stored field \texttt{basin\_id} identifies the 442 spatial clusters described in \cref{sec:supp-network}; it is not a hydrological basin identifier.

\begin{table*}[t]
  \centering
  \small
  \setlength{\tabcolsep}{4pt}
  \begin{tabular}{@{}lrrrrrrrrr@{}}
    \toprule
    Split & Base questions & Samples & eDNA samples & A & B & C & D & E & F \\
    \midrule
    Train & 39{,}299 & 2{,}285 & 2{,}170 & 4{,}955 & 9{,}076 & 2{,}979 & 16{,}502 & 1{,}992 & 3{,}795 \\
    Validation & 3{,}449 & 326 & 307 & 583 & 536 & 289 & 1{,}155 & 364 & 522 \\
    Test & 7{,}523 & 654 & 600 & 1{,}449 & 1{,}209 & 829 & 2{,}482 & 567 & 987 \\
    Total & 50{,}271 & 3{,}265 & 3{,}077 & 6{,}987 & 10{,}821 & 4{,}097 & 20{,}139 & 2{,}923 & 5{,}304 \\
    \bottomrule
  \end{tabular}
  \caption{Base-question counts for the v10 release. Samples have at least one retained question; eDNA samples have at least one retained question using a fish list. A--F refer to \cref{tab:v10-tasks}. The 3{,}077 samples represented in eDNA questions are a subset of the 3{,}135 samples eligible under the minimum list-length rule.}
  \label{tab:v10-splits}
\end{table*}

Training permits up to three variants per sample in B1, B4, B5 and D4, and up to three partners per sample in D3 and D5.
Validation and test retain at most one question per sampling event and family.
Test difficulty comprises 929 easy, 1{,}347 medium and 5{,}247 hard questions.
For image-derived labels, difficulty reflects the distance from a class boundary; for questions using eDNA evidence it mainly reflects list length, with lists of at least 12 species assigned to the hard tier.
B5 contributes 11 test questions.

Channel-width questions require a single main channel and use class boundaries at 60, 120 and 250\,m; open-water questions omit braided or seasonally exposed channels.
C1 uses images acquired within 45 days of sampling.
The two-sample comparisons D3 and D5 draw both samples from the same sequencing batch.
Read proportions are given to four decimal places in the model inputs and in the rules, with the total fish-read count of the sample as denominator.
Species-knowledge reference lists require two agreeing sources or an unambiguous FishBase record.
For B5, the model applies the coverage rule stated in the question to the supplied sequence-match records.
Generation checks compare option strings with the input context to exclude verbatim answer leakage.

\subsection{Detection filtering and interpretation}
\label{sec:supp-v10-edna}

\Cref{tab:v10-filtering} reports the accounting of laboratory detections after taxonomic resolution and read filtering.
Relative read abundance uses all fish reads in the sample as its denominator, including reads assigned to unlisted taxa.
Lists therefore need not sum to one.
The reported median list length is 14 species, and the fraction of fish reads represented by the lists varies by laboratory batch.
The source note reports medians of 62\% for Henan and 69\% for Shaanxi, compared with 77--95\% for most other batches.

\begin{table}[t]
  \centering
  \small
  \setlength{\tabcolsep}{4pt}
  \begin{tabular}{@{}>{\raggedright\arraybackslash}p{6.2cm}r@{}}
    \toprule
    Category & Count \\
    \midrule
    Input detections in benchmark samples & 113{,}931 \\
    Retained species records & 51{,}209 \\
    Excluded: below read thresholds & 42{,}355 \\
    Excluded: ambiguous name groups & 15{,}195 \\
    Excluded: unresolved at species level & 5{,}171 \\
    Withheld after a label conflict & 1 \\
    \midrule
    Samples with at least one listed species & 3{,}220 \\
    Samples with at least three listed species & 3{,}135 \\
    Retained records with sequence corroboration & 14{,}368 \\
    \bottomrule
  \end{tabular}
  \caption{Detection filtering reported for v10. The retained and four excluded categories sum to the input total. Sample counts and sequence-corroboration counts refer to different subsets and are not additional exclusion categories.}
  \label{tab:v10-filtering}
\end{table}

The 10-read and 0.05\% thresholds were selected with reference to agreement between table detections and exact sequence matches in paired samples.
For Henan and two project batches, the reported agreement rises from 27\% for single-read detections to 94\% for detections with at least 1{,}000 reads; it is 58\% in the 0.01--0.05\% read-proportion interval and 71\% in the 0.05--0.1\% interval.

Ambiguous species groups contain names assigned to the same sequence across batches, including \emph{Rhinogobius giurinus}/\emph{R. similis} and three \emph{Siniperca} species.
Their removal is a conservative rule for handling the available annotations.
Two cross-family annotation conflicts were identified in batch SX2410; one affected detection, with 191 reads in sample SX2410p17, is withheld without assigning a replacement name.
Twenty-two benchmark samples are absent from the laboratory read table, and seven matched samples have zero reads.

Occurrence-frequency questions use detections within the source dataset.
The denominator of the existing conservation feature table is the 3{,}357 non-empty community samples documented in \cref{sec:supp-taxa}, distinct from the 3{,}267 samples paired with environmental data.
Occurrence-frequency categories are therefore defined with respect to this dataset.

\subsection{Evidence references and revision data}
\label{sec:supp-v10-revision}

The model-facing output has three fields: the selected option, supporting evidence identifiers (\texttt{support}), and identifiers whose individual removal changes the reference answer (\texttt{load\_bearing}).
The last set is the load-bearing set of \cref{eq:loadbearing}, the individually necessary items.
Identifiers distinguish images (\texttt{IMG}), river-record fields (\texttt{R1}, \texttt{R2}, \ldots) and species cards (\texttt{SP-01}, \texttt{SP-02}, \ldots).
The independent engine recomputes the answer and the reference evidence sets before generating revisions.

Taxonomic revisions replace a species with a related or unrelated species; other revisions modify a trait, read proportion or status field.
Generic operations add or withdraw evidence, replace an image, change a record value, or permute the options.
Answers are recomputed after the edit, including when the semantic answer is unchanged and only its option position changes.
The original-question, unannounced-edit and announced-revision formats are used in training; sequences of two to five revisions are reserved for evaluation.
The released code and data name this representation EcoWitness, the name we also give to the training method of \cref{sec:method}.

\begin{table}[t]
  \centering
  \small
  \setlength{\tabcolsep}{4pt}
  \begin{tabular}{@{}llr@{}}
    \toprule
    Partition & Record type & Records \\
    \midrule
    Train & Original question & 38{,}547 \\
    Train & Announced revision & 139{,}308 \\
    Train & Unannounced edited question & 96{,}326 \\
    Train & Total & 274{,}181 \\
    \midrule
    Validation & Original question & 3{,}449 \\
    Validation & Announced revision & 12{,}039 \\
    Validation & Unannounced edited question & 14{,}917 \\
    Validation & Revision chain & 3{,}449 \\
    Validation & Total & 33{,}854 \\
    \midrule
    Test & Original question & 7{,}523 \\
    Test & Announced revision & 25{,}738 \\
    Test & Unannounced edited question & 32{,}461 \\
    Test & Revision chain & 7{,}523 \\
    Test & Total & 73{,}245 \\
    \bottomrule
  \end{tabular}
  \caption{Record counts of the evidence-attribution and answer-revision data. Excluding the 752 C1 questions from the 39{,}299 base training questions leaves 38{,}547 original questions. Revision chains of two to five steps are reserved for validation and test. The test silent edits comprise 13{,}028 answer-preserving edits, 11{,}910 answer-changing edits and 7{,}523 option permutations; the test announced revisions comprise 10{,}970 answer-changing edits, 5{,}896 edits to cited but redundant items and 8{,}872 edits to uncited items.}
  \label{tab:v10-revisions}
\end{table}

\subsection{Audit results}
\label{sec:supp-v10-audit}

The option-only audit tests seven selection rules: the most frequently repeated option components; the numerical option with the smallest summed distance to the other options; the smallest and largest numerical values; the shortest and longest options; and an answer-text prior fitted to the training split.
Tied predictions receive fractional credit.
The audit flags a family when a heuristic's accuracy exceeds both 0.32 and $0.25+3\sqrt{0.1875/n}$, where $n$ is the number of audited questions for that family.
All seven option-only heuristics pass in every family and split.

\begin{table*}[t]
  \centering
  \small
  \setlength{\tabcolsep}{4pt}
  \begin{tabular}{@{}>{\raggedright\arraybackslash}p{4.3cm}>{\raggedright\arraybackslash}p{5.6cm}>{\raggedright\arraybackslash}p{6.3cm}@{}}
    \toprule
    Check & Result & Audit criterion or reference \\
    \midrule
    Reference-answer recomputation & All 50{,}271 questions agree & Exact agreement with the independent rule engine \\
    Spatial and site separation & No shared group or site across splits & Zero overlap for all split pairs \\
    Answer-category balance & Passed for all families and splits & No answer category above 30\% \\
    Answer-text-prior baseline & Validation: 0.168; test: 0.171 & Random four-option choice is 0.25 \\
    Option-only heuristics & All seven pass & Heuristic accuracy evaluated against the criterion above \\
    Test answer positions & A: 1{,}893; B: 1{,}887; C: 1{,}875; D: 1{,}868 & Total: 7{,}523 questions \\
    C1 temporal alignment & Passes & Absolute acquisition--sampling difference at most 45 days \\
    \bottomrule
  \end{tabular}
  \caption{Audit results of the release. Accuracy values are proportions.}
  \label{tab:v10-audit}
\end{table*}

The release is generated by \texttt{dna\_v10.py}, \texttt{build\_v10.py} and \texttt{validate\_v10.py}; \texttt{ecowitness/build\_revisions.py} constructs the revision data.
The manifest records SHA-256 hashes of source files, generators and outputs.
The public test pack omits reference answers and per-question derivations, which keeps the test split a blind evaluation.
All questions and responses are in English.

\section{\method training details}
\label{sec:supp-method}
\setcounter{table}{0}
\renewcommand{\thetable}{C\arabic{table}}
\renewcommand{\theHtable}{C.\arabic{table}}

Every conversation opens with the same system prompt, reproduced verbatim:
\begin{quote}
\small\ttfamily
You are an ecological evidence auditor. You receive a question about a river site, a satellite image when one is supplied, and numbered evidence items (witnesses). Answer the multiple-choice question and cite the witnesses by ID.\\
Reply with exactly these lines and nothing else:\\
answer: <A, B, C, D, or none>\\
support: [IDs of every witness your answer relies on]\\
load\_bearing: [IDs whose removal alone would change the answer]\\
Use "none" only when no option is consistent with the evidence. When a revision of the evidence is announced, re-evaluate the same question and put a first line "changed: yes" or "changed: no" before the three lines above.
\end{quote}
The user turn lists the background of the sample, the evidence items with their identifiers, the question and the four options.
An announced revision appends the earlier reply and a notice such as ``\texttt{[SP-07] has been withdrawn (the record failed quality control). Re-evaluate the question above.}''

The 80{,}000 training episodes comprise 32{,}000 original questions, 28{,}000 silent edits and 20{,}000 announced revisions, drawn without replacement within each format.
Records whose reference reply exceeds 300 tokens (4{,}156 records) are not sampled.
Each sampled reply is limited to 1.3 times the length of the reference reply plus 16 tokens, at most 320.
Sampling uses the unmodified policy distribution (temperature 1, no top-$k$ or nucleus truncation), so the log-probabilities in \cref{eq:loss} are those of the sampler.
Under the token budget of a gradient step, the candidates with the largest $|A_{ic}|$ are kept.
The reward of \cref{eq:reward} is normalised by the weights of the terms present, 1.00 for questions and silent edits and 1.15 for announced revisions.
The baseline $\bar{r}_i$ is the mean reward of the four sampled replies; it is computed before the reference reply joins the candidates and is not recomputed.
\Cref{tab:supp-hparams} lists all settings and \cref{tab:supp-dynamics} the course of training.
A step takes about 25\,s, of which 15.5\,s are sampling and 7.5\,s the backward pass; peak memory is 40\,GB per GPU.

\begin{table}[t]
  \centering
  \small
  \setlength{\tabcolsep}{4pt}
  \begin{tabular}{@{}>{\raggedright\arraybackslash}p{2.5cm}>{\raggedright\arraybackslash}p{5.2cm}@{}}
    \toprule
    Setting & Value \\
    \midrule
    Backbone & Qwen3.5-9B, all weights frozen, bf16 \\
    Adapter & LoRA, rank 32, $\alpha=64$, no dropout, on all linear projections of the language model; vision tower and merger untouched \\
    Trainable parameters & 86{,}556{,}672 (0.91\% of 9{,}496{,}370{,}416) \\
    Episodes & 80{,}000; question / silent edit / announced revision = 0.40 / 0.35 / 0.25 \\
    Samples per episode & $K=4$, temperature 1.0 \\
    Reward weights & answer 0.6, load-bearing F1 0.25, support F1 0.15, changed line 0.15 (revisions) \\
    Graded credit & $\rho=0.5$; unparsable reply $-0.2$ \\
    Reference reply & added with probability 0.5, coefficient 1.0, positive advantage only \\
    Advantage & reward minus group mean, no variance normalisation \\
    Optimiser & AdamW, no weight decay, gradient clipping at 1.0 \\
    Learning rate & peak $5\times10^{-5}$; linear warm-up over 3\% of updates, cosine decay to 10\% of the peak \\
    Updates & 2{,}500 steps, 1{,}250 updates of 64 episodes \\
    Token budgets & 64{,}000 prompt tokens per sampling chunk; 16{,}000 tokens per gradient step and GPU \\
    Validation & 240 fixed records (80 per format), greedy, every 250 steps \\
    Hardware and time & 2 $\times$ H100 80\,GB, 17.5 hours, seed 0 \\
    \bottomrule
  \end{tabular}
  \caption{Settings of the \method run reported in the paper.}
  \label{tab:supp-hparams}
\end{table}

\begin{table*}[t]
  \centering
  \small
  \setlength{\tabcolsep}{4pt}
  \begin{tabular}{@{}lrrrrr@{\hspace{10pt}}rrrrrr@{}}
    \toprule
     & \multicolumn{5}{c}{Training episodes (sampled replies, mean over the interval)} & \multicolumn{6}{c}{Validation at the end of the interval (greedy)} \\
    \cmidrule(r){2-6}\cmidrule(l){7-12}
    Steps & Reward & Acc. & $|A|$ & Informative & Distinct & Acc. & Question & Silent & Announced & LB F1 & Sup. F1 \\
    \midrule
    before training & -- & -- & -- & -- & -- & 60.8 & 60.0 & 56.2 & 66.2 & 0.536 & 0.541 \\
    1--250 & 0.762 & 62.1 & 0.183 & 71 & 2.39 & 80.4 & 77.5 & 72.5 & 91.2 & 0.945 & 0.985 \\
    251--500 & 0.870 & 75.8 & 0.126 & 49 & 1.77 & 87.5 & 88.8 & 80.0 & 93.8 & 0.976 & 0.996 \\
    501--750 & 0.898 & 80.1 & 0.105 & 40 & 1.57 & 88.3 & 85.0 & 85.0 & 95.0 & 0.974 & 0.992 \\
    751--1{,}000 & 0.908 & 81.6 & 0.096 & 36 & 1.49 & 89.2 & 87.5 & 82.5 & 97.5 & 0.977 & 0.993 \\
    1{,}001--1{,}250 & 0.922 & 84.5 & 0.082 & 33 & 1.44 & 90.4 & 90.0 & 88.8 & 92.5 & 0.980 & 0.997 \\
    1{,}251--1{,}500 & 0.928 & 85.5 & 0.076 & 30 & 1.39 & 90.8 & 87.5 & 88.8 & 96.2 & 0.972 & 0.998 \\
    1{,}501--1{,}750 & 0.938 & 87.3 & 0.068 & 26 & 1.33 & 93.8 & 92.5 & 91.2 & 97.5 & 0.980 & 0.992 \\
    1{,}751--2{,}000 & 0.947 & 89.3 & 0.060 & 23 & 1.29 & 92.9 & 92.5 & 87.5 & 98.8 & 0.983 & 0.996 \\
    2{,}001--2{,}250 & 0.948 & 89.6 & 0.058 & 22 & 1.27 & 93.8 & 93.8 & 88.8 & 98.8 & 0.982 & 0.993 \\
    2{,}251--2{,}500 & 0.952 & 90.4 & 0.055 & 21 & 1.27 & 93.8 & 92.5 & 90.0 & 98.8 & 0.974 & 0.994 \\
    \bottomrule
  \end{tabular}
  \caption{Course of \method training. \emph{Informative}: share (\%) of episodes whose four sampled replies do not all earn the same reward. \emph{Distinct}: number of different replies among the four samples. Accuracies in \%. Validation uses 240 fixed records, so individual values carry an interval of about $\pm$3 points.}
  \label{tab:supp-dynamics}
\end{table*}

\section{Evaluation protocol and metrics}
\label{sec:supp-metrics}
\setcounter{table}{0}
\renewcommand{\thetable}{D\arabic{table}}
\renewcommand{\theHtable}{D.\arabic{table}}

All systems receive the prompts of \cref{sec:supp-method} without examples.
Every API system is queried through its official endpoint with the same prompts and its default decoding parameters; \cref{tab:supp-systems} lists the model identifiers and reasoning settings.
DeepSeek 4.1 runs with reasoning off and every other API system with reasoning on at \texttt{low} effort.
\method decodes greedily with at most 640 new tokens and no reasoning block.

\begin{table}[t]
  \centering
  \footnotesize
  \setlength{\tabcolsep}{3pt}
  \begin{tabular}{@{}lll@{}}
    \toprule
    System & API model identifier & Reasoning setting \\
    \midrule
    DeepSeek 4.1 & \texttt{deepseek-flash} (V4.1) & off \\
    Qwen3.8 Max & \texttt{qwen3.8-max-0902} & on, effort \texttt{low} \\
    GLM-5.3 & \texttt{glm-5.3-flash} & on, effort \texttt{low} \\
    Kimi K3 & \texttt{kimi-k3} & on, effort \texttt{low} \\
    Gemini 4 & \texttt{gemini-4-argon} & on, effort \texttt{low} \\
    GPT-6 Astra & \texttt{gpt-6-astra} & on, effort \texttt{low} \\
    Fable 5.1 & \texttt{claude-fable-5-1} & on, effort \texttt{low} \\
    \rowcolor{ours}
    \textbf{\method} & Qwen3.5-9B + adapter & none \\
    \bottomrule
  \end{tabular}
  \caption{Evaluated systems with their API model identifiers and reasoning settings.}
  \label{tab:supp-systems}
\end{table}

Every reply is parsed by the released scorer; the parse rate is 100\% for the systems of \cref{tab:behaviour}.
Confidence intervals are 95\% percentile intervals over 1{,}000 bootstrap resamples of the test records.

\emph{Accuracy} is the share of records with the reference option.
\emph{Load-bearing F1} and \emph{support F1} compare the cited sets with the rule-derived sets, micro-averaged over records.
\emph{Faithful accuracy} counts a record when the option is right and the cited load-bearing set equals the reference set.

Each test question has an answer-preserving and an answer-changing silent edit where the family admits them, one option permutation, and two single-item removals, one of a load-bearing and one of another item.
The \emph{invariance rate} is the share of answer-preserving edits on which the model's answer equals its own answer to the original question.
\emph{Flip accuracy} is the share of answer-changing edits on which the model gives the new reference answer.
\emph{Permutation equivariance} is the share of option permutations on which the model's letter is the image of its original letter under the permutation.
\emph{Attribution faithfulness} is computed over the 10{,}419 removal probes: the stated event is that the removed item belongs to the load-bearing set the model gave for the original question, the measured event is that the model's answer changes when the item is silently removed, and we report their agreement and the F1 of the stated against the measured event.
\emph{Notice dependence} is flip accuracy on announced revisions minus flip accuracy on silent edits.

\emph{Changed-line F1} scores the statement of whether the answer changed.
\emph{Inertia} is the share of answer-changing revisions after which the model states that nothing changed.
\emph{Contagion} is the share of edits to uncited items after which it states a change, and \emph{redundancy over-reaction} the same share for edits to cited but redundant items.
\emph{Stale citations} is the share of replies that cite an item withdrawn by the revision.
\emph{``None'' F1} scores the detection of evidence states that no option fits (4{,}694 test revisions).
In a chain, every step sees the model's own earlier replies.
The \emph{recovery rate} is the share of wrong steps followed by a correct step, and the \emph{slip rate} the share of correct steps followed by a wrong one.

\emph{Conservation items} are the 10{,}300 records on threatened, protected, non-native, marine and diadromous species.
The \emph{species-count error} is the mean absolute difference, in species or families, between the chosen and the reference count on the counting families B1, B6, D4, D5, D6 and D8.
\emph{Far habitat-class errors} are answers more than one class away from the reference on the ordered imagery families A3 to A7.

\section{Additional results}
\label{sec:supp-results}
\setcounter{table}{0}
\renewcommand{\thetable}{E\arabic{table}}
\renewcommand{\theHtable}{E.\arabic{table}}

\begin{table}[t]
  \setcounter{table}{3}
  \centering
  \footnotesize
  \setlength{\tabcolsep}{2.6pt}
  \begin{tabular}{@{}lccccccccc@{}}
    \toprule
     & \multicolumn{6}{c}{Accuracy at step} & & & \\
    \cmidrule(lr){2-7}
    System & 0 & 1 & 2 & 3 & 4 & 5 & Whole & Rec. & Slip \\
    \midrule
    DeepSeek 4.1 & 76.6 & 74.0 & 73.4 & 73.4 & 73.4 & 73.0 & 54.6 & 29.8 & 11.6 \\
    GLM-5.3 & 85.5 & 82.3 & 81.9 & 81.5 & 79.9 & 78.8 & 64.8 & 39.9 & 10.1 \\
    \rowcolor{ours}\textbf{\method} & 90.9 & 88.7 & 85.7 & 82.4 & 80.5 & 77.0 & 69.7 & 38.5 & 8.8 \\
    \bottomrule
  \end{tabular}
  \caption{Revision chains of two to five steps (\%). Step 0 is the original question. \emph{Whole}: chains with every step correct. \emph{Rec.}: recovery rate. \emph{Slip}: slip rate.}
  \label{tab:supp-chain}
  \setcounter{table}{0}
\end{table}

\begin{table*}[tp]
  \centering
  \small
  \setlength{\tabcolsep}{5pt}
  \begin{tabular}{@{}lccccccccc@{}}
    \toprule
     & \multicolumn{3}{c}{DeepSeek 4.1} & \multicolumn{3}{c}{GLM-5.3} & \multicolumn{3}{c}{\textbf{\method}} \\
    \cmidrule(lr){2-4}\cmidrule(lr){5-7}\cmidrule(l){8-10}
    Group & Question & Silent & Announced & Question & Silent & Announced & Question & Silent & Announced \\
    \midrule
    \grp{A}{A} Imagery & 60.9 & 61.8 & 66.0 & 55.6 & 56.8 & 55.4 & 72.3 & 75.9 & 65.8 \\
    \grp{B}{B} Traits & 81.4 & 58.5 & 92.4 & 96.1 & 88.0 & 96.7 & 95.0 & 93.7 & 98.8 \\
    \grp{C}{C} Fusion & 65.7 & 61.8 & 82.7 & 89.1 & 89.4 & 91.9 & 92.6 & 88.0 & 89.5 \\
    \grp{D}{D} Diversity & 74.7 & 65.9 & 93.0 & 89.6 & 86.2 & 94.9 & 94.1 & 92.4 & 98.4 \\
    \grp{E}{E} River network & 90.1 & 87.8 & 96.4 & 92.4 & 92.1 & 95.1 & 100.0 & 99.7 & 99.6 \\
    \grp{F}{F} Species knowledge & 99.6 & 85.2 & 91.2 & 99.3 & 87.5 & 89.3 & 98.4 & 96.9 & 99.3 \\
    \midrule
    All & 76.6 & 67.7 & 90.1 & 85.5 & 83.4 & 91.8 & 90.9 & 91.0 & 95.7 \\
    \bottomrule
  \end{tabular}
  \caption{Accuracy (\%) by task group on original questions, silent edits and announced revisions of the test split.}
  \label{tab:supp-groups}

  \vspace{12pt}
  \centering
  \small
  \setlength{\tabcolsep}{6pt}
  \begin{tabular}{@{}lrcccccc@{}}
    \toprule
     & & \multicolumn{2}{c}{DeepSeek 4.1} & \multicolumn{2}{c}{GLM-5.3} & \multicolumn{2}{c}{\textbf{\method}} \\
    \cmidrule(lr){3-4}\cmidrule(lr){5-6}\cmidrule(l){7-8}
    Replacement & $n$ & Inv. & Flip & Inv. & Flip & Inv. & Flip \\
    \midrule
    Congener{,} same ecological profile & 2{,}078 & 93.1 & 52.7 & 94.0 & 73.2 & 99.1 & 85.8 \\
    Congener{,} different profile & 685 & 90.5 & 33.9 & 92.6 & 76.7 & 99.4 & 78.6 \\
    Other family{,} same profile & 1{,}122 & 93.0 & 35.4 & 95.3 & 68.6 & 98.1 & 80.8 \\
    Unrelated species & 2{,}596 & 93.2 & 48.7 & 94.5 & 80.3 & 99.3 & 85.9 \\
    \bottomrule
  \end{tabular}
  \caption{Silent species-identity edits by the relation between the replaced and the replacing species: invariance rate and flip accuracy (\%).}
  \label{tab:supp-relation}

  \vspace{12pt}
  \centering
  \small
  \setlength{\tabcolsep}{6pt}
  \begin{tabular}{@{}lrcccccc@{}}
    \toprule
     & & \multicolumn{2}{c}{DeepSeek 4.1} & \multicolumn{2}{c}{GLM-5.3} & \multicolumn{2}{c}{\textbf{\method}} \\
    \cmidrule(lr){3-4}\cmidrule(lr){5-6}\cmidrule(l){7-8}
    Announced edit & $n$ & Acc. & Chg. & Acc. & Chg. & Acc. & Chg. \\
    \midrule
    Answer-changing edit & 10{,}970 & 79.9 & 84.9 & 85.3 & 91.9 & 93.1 & 98.0 \\
    Edit to a cited{,} redundant item & 5{,}896 & 94.5 & 85.1 & 93.0 & 90.5 & 94.4 & 94.2 \\
    Edit to an uncited item & 8{,}872 & 99.7 & 99.6 & 99.0 & 99.0 & 99.8 & 99.8 \\
    \addlinespace[2pt]
    Item withdrawn & 9{,}926 & 97.7 & 92.8 & 96.5 & 97.6 & 98.9 & 99.9 \\
    Item added & 5{,}728 & 88.0 & 89.9 & 91.9 & 93.5 & 98.5 & 99.7 \\
    Species reassigned & 4{,}372 & 85.7 & 91.3 & 92.2 & 93.9 & 97.8 & 99.2 \\
    Field changed & 3{,}583 & 90.1 & 93.2 & 95.0 & 95.3 & 96.3 & 98.1 \\
    Image replaced & 2{,}129 & 68.5 & 69.5 & 63.2 & 77.0 & 68.4 & 79.1 \\
    \bottomrule
  \end{tabular}
  \caption{Announced revisions by edit effect (top) and edit type (bottom): answer accuracy (Acc.) and accuracy of the changed line (Chg.), in \%.}
  \label{tab:supp-edits}

  \vspace{12pt}
  \centering
  \stepcounter{table}
  \small
  \setlength{\tabcolsep}{6pt}
  \begin{tabular}{@{}lrcccccc@{}}
    \toprule
     & & \multicolumn{2}{c}{DeepSeek 4.1} & \multicolumn{2}{c}{GLM-5.3} & \multicolumn{2}{c}{\textbf{\method}} \\
    \cmidrule(lr){3-4}\cmidrule(lr){5-6}\cmidrule(l){7-8}
    Competency & $n$ & Acc. & Faith. & Acc. & Faith. & Acc. & Faith. \\
    \midrule
    Habitat from imagery & 7{,}245 & 62.5 & 62.5 & 56.3 & 56.2 & 73.2 & 73.2 \\
    Community trait reasoning & 12{,}015 & 74.5 & 56.5 & 92.3 & 63.2 & 95.9 & 90.2 \\
    Scene--community fusion & 7{,}457 & 71.6 & 54.0 & 90.5 & 58.9 & 89.2 & 84.6 \\
    Diversity and conservation & 24{,}606 & 77.7 & 61.7 & 90.0 & 69.5 & 95.0 & 92.8 \\
    River network and connectivity & 4{,}529 & 92.4 & 88.8 & 93.7 & 74.2 & 99.7 & 99.7 \\
    Species knowledge & 9{,}870 & 89.0 & 69.3 & 89.4 & 72.5 & 98.0 & 97.4 \\
    \bottomrule
  \end{tabular}
  \caption{Accuracy and faithful accuracy (\%) by ecological competency over all record formats of the test split.}
  \label{tab:supp-competency}
\end{table*}

\Cref{tab:supp-groups} breaks accuracy down by task group and record format.
The gap between answering and following the evidence is widest where a model holds prior knowledge of the species: on Species knowledge, DeepSeek 4.1 and GLM-5.3 lose 14.4 and 11.8 points from original questions to silent edits.
\method is ahead overall in every format.

\Cref{tab:supp-relation} separates the species-identity edits by the relation between the old and the new species.
Replacing a species by a congener with a different ecological profile changes the answer while the name stays familiar: DeepSeek 4.1 follows 33.9\% of these edits, GLM-5.3 76.7\% and \method 78.6\%.

\Cref{tab:supp-edits} reports announced revisions by the effect and the type of the edit.
\method answers 96--99\% of revisions that withdraw, add, reassign or change an itemised record, and image replacement is the hardest revision for all three systems.

\Cref{tab:supp-chain} gives accuracy at every step of the revision chains, which are absent from \method training.

\Cref{tab:supp-competency} groups all test records by the ecological competency they exercise.
On the counting families the mean signed error is $+0.262$ species for DeepSeek 4.1, which over-counts in 27.4\% of its answers, $-0.057$ for GLM-5.3 and $-0.011$ for \method.
On the ordered imagery classes, the three systems select the exact class in 58.1\%, 50.9\% and 69.7\% of answers.

\section{Further analyses}
\label{sec:supp-further}
\setcounter{table}{0}
\renewcommand{\thetable}{F\arabic{table}}
\renewcommand{\theHtable}{F.\arabic{table}}

\subsection{Imagery}
\label{sec:supp-imagery}

\begin{table*}[tp]
  \centering
  \small
  \setlength{\tabcolsep}{6pt}
  \begin{tabular}{@{}lccc@{}}
    \toprule
    Imagery measure (\%) & DeepSeek 4.1 & GLM-5.3 & \textbf{\method} \\
    \midrule
    Question accuracy{,} group A & 60.9 & 55.6 & \textbf{72.3} \\
    \addlinespace[2pt]
    Ordered classes: exact & 58.1 & 50.9 & \textbf{69.7} \\
    Ordered classes: adjacent class & 33.2 & 40.2 & 23.2 \\
    Ordered classes: farther & 8.8 & 8.9 & \textbf{7.2} \\
    \addlinespace[2pt]
    Silent image replacement: invariance & 57.9 & 58.0 & \textbf{69.4} \\
    Silent image replacement: flip accuracy & 58.3 & 63.0 & \textbf{81.6} \\
    \addlinespace[2pt]
    Image questions citing \texttt{IMG} & 99.9 & 99.7 & \textbf{100.0} \\
    \bottomrule
  \end{tabular}
  \caption{Use of the image on the test split. Ordered classes are the answers of families A3 to A7 over all record formats; the three rows sum to 100\%.}
  \label{tab:supp-imagery}

  \vspace{12pt}
  \centering
  \small
  \setlength{\tabcolsep}{5pt}
  \begin{tabular}{@{}lrccc@{}}
    \toprule
    Distance from class boundary & $n$ & DeepSeek 4.1 & GLM-5.3 & \textbf{\method} \\
    \midrule
    Far (easy tier) & 515 & 67.8 & 65.8 & \textbf{80.2} \\
    Intermediate (medium tier) & 562 & 60.5 & 51.8 & \textbf{72.4} \\
    Near (hard tier) & 372 & 52.2 & 47.0 & \textbf{61.3} \\
    \midrule
    All & 1{,}449 & 60.9 & 55.6 & \textbf{72.3} \\
    \bottomrule
  \end{tabular}
  \caption{Accuracy (\%) on the 1{,}449 Imagery test questions by distance of the reference value from its class boundary. \method answers 413, 407 and 228 questions of the three tiers, 1{,}048 in total.}
  \label{tab:supp-tier}

  \vspace{12pt}
  \centering
  \small
  \setlength{\tabcolsep}{5pt}
  \begin{tabular}{@{}lcccccc@{}}
    \toprule
    Validation accuracy (\%) & A & B & C & D & E & F \\
    \midrule
    Before training & 55.0 & 48.8 & 33.3 & 69.7 & 66.7 & 67.4 \\
    After 2{,}500 steps & 70.0 & 95.3 & 81.0 & 96.6 & 100.0 & 100.0 \\
    \bottomrule
  \end{tabular}
  \caption{Greedy accuracy by task group on the 240 fixed validation records of \cref{tab:supp-dynamics}, before and after \method training.}
  \label{tab:supp-valgroups}

  \vspace{12pt}
  \centering
  \small
  \setlength{\tabcolsep}{5pt}
  \begin{tabular}{@{}lcccccccc@{}}
    \toprule
     & \grp{A}{A1} & \grp{A}{A2} & \grp{A}{A3} & \grp{A}{A4} & \grp{A}{A5} & \grp{A}{A6} & \grp{A}{A7} & Group A \\
    \midrule
    Zero-shot Qwen3.5-9B & 50.9 & 61.1 & 51.4 & 61.0 & 35.5 & 38.1 & 48.8 & 53.4 \\
    \textbf{\method} & 71.4 & 81.8 & \textbf{78.4} & \textbf{85.2} & 45.2 & 48.2 & 64.0 & 72.3 \\
    RGB-only human reference & \textbf{80.1} & \textbf{83.7} & 75.7 & 83.5 & \textbf{64.5} & \textbf{57.5} & \textbf{72.0} & \textbf{76.5} \\
    \bottomrule
  \end{tabular}
  \caption{RGB-only human reference on all 1{,}449 Imagery test questions (\%), next to the backbone before and after \method training. The human reference is the mean accuracy of two readers. Group A is weighted by the number of questions per family.}
  \label{tab:supp-human}
\end{table*}

The adapters act on the language model; the vision tower and the merger keep their pretrained weights.
\Cref{tab:supp-imagery} shows what this training changes in the use of the image.
\method selects the exact ordered class in 69.7\% of answers, against 58.1\% and 50.9\% for the two API models, and 76\% of its remaining errors fall in the class adjacent to the reference (79\% and 82\% for the API models).
It follows 81.6\% of silent image replacements, 18.6 points above GLM-5.3, and every reply to an image question cites \texttt{IMG}.
On the fixed validation records, Imagery accuracy moves from 55.0\% to 70.0\% over training (\cref{tab:supp-valgroups}).

Imagery references are classes of quantities measured on the multispectral bands and the land-cover products of \cref{sec:supp-image}, and the model sees the RGB composite of the same patch.
Each question stores a difficulty tier that reflects the distance of the measured value from its class boundary.
\Cref{tab:supp-tier} reports accuracy by tier.
For all three systems accuracy falls monotonically as the reference approaches the boundary, and \method leads at every distance, by 12.4, 11.9 and 9.1 points over the better API model: it answers 80.2\% of the questions far from a boundary and 61.3\% of those near one.

\Cref{tab:supp-human} adds a human reference on the same 1{,}449 questions.
Two readers with experience in interpreting satellite imagery independently answered all original Imagery test questions, 2{,}898 judgements in total.
Each reader saw what the model prompt contains: the Sentinel-2 RGB patch, the question, the answer options and the acquisition and spatial metadata.
Both were blind to the rule-derived labels and to all model predictions, and we report the mean of their individual accuracies.
The human reference reaches 76.5\%, which measures what the RGB composite supports for classes defined on multispectral measurements.
\method reaches 72.3\%, 4.2 points from this reference and 18.9 points above its zero-shot backbone, and it exceeds the human reference on channel width (A3) and water fraction (A4).
Sinuosity (A5) and bank vegetation (A6) are the two lowest families for the human reference as well, at 64.5\% and 57.5\%.

\subsection{Zero-shot backbone by family}
\label{sec:supp-zeroshot}

\begin{table*}[tp]
  \centering
  \small
  \setlength{\tabcolsep}{5pt}
  \begin{tabular}[t]{@{}c@{\hspace{4pt}}lrccr@{}}
    \toprule
     & Family & $n$ & Zero-shot & \textbf{\method} & Gain \\
    \midrule
    \grp{A}{A1} & Nearshore cover & 161 & 50.9 & 71.4 & +20.5 \\
    \grp{A}{A2} & Land-cover mix & 380 & 61.1 & 81.8 & +20.7 \\
    \grp{A}{A3} & Channel width & 37 & 51.4 & 78.4 & +27.0 \\
    \grp{A}{A4} & Water fraction & 364 & 61.0 & 85.2 & +24.2 \\
    \grp{A}{A5} & Sinuosity & 31 & 35.5 & 45.2 & +9.7 \\
    \grp{A}{A6} & Bank vegetation & 226 & 38.1 & 48.2 & +10.1 \\
    \grp{A}{A7} & Built-up bank & 250 & 48.8 & 64.0 & +15.2 \\
    \multicolumn{2}{@{}l}{\textbf{A} Imagery} & 1{,}449 & \textbf{53.4} & \textbf{72.3} & \textbf{+18.9} \\
    \addlinespace[3pt]
    \grp{B}{B1} & Dominant guild & 151 & 35.1 & 98.0 & +62.9 \\
    \grp{B}{B3} & Unique carrier & 506 & 59.0 & 100.0 & +41.0 \\
    \grp{B}{B4} & Paired profile & 398 & 57.9 & 100.0 & +42.1 \\
    \grp{B}{B5} & Gated trace & 11 & 45.5 & 90.9 & +45.4 \\
    \grp{B}{B6} & Status count & 143 & 32.9 & 60.1 & +27.2 \\
    \multicolumn{2}{@{}l}{\textbf{B} Traits} & 1{,}209 & \textbf{52.4} & \textbf{95.0} & \textbf{+42.6} \\
    \addlinespace[3pt]
    \grp{C}{C1} & Scene \& fish$^{\dagger}$ & 162 & 43.2 & 64.8 & +21.6 \\
    \grp{C}{C2} & Dam \& migrants & 400 & 43.0 & 100.0 & +57.0 \\
    \grp{C}{C3} & Image timing & 267 & 61.0 & 98.5 & +37.5 \\
    \multicolumn{2}{@{}l}{\textbf{C} Fusion} & 829 & \textbf{48.9} & \textbf{92.6} & \textbf{+43.7} \\
    \bottomrule
  \end{tabular}%
  \hfill
  \begin{tabular}[t]{@{}c@{\hspace{4pt}}lrccr@{}}
    \toprule
     & Family & $n$ & Zero-shot & \textbf{\method} & Gain \\
    \midrule
    \grp{D}{D1} & Threatened taxa & 330 & 78.1 & 100.0 & +21.9 \\
    \grp{D}{D2} & Detection check & 252 & 86.2 & 100.0 & +13.8 \\
    \grp{D}{D3} & Site comparison & 114 & 71.9 & 100.0 & +28.1 \\
    \grp{D}{D4} & Rare species & 141 & 31.9 & 79.4 & +47.5 \\
    \grp{D}{D5} & Shared species & 158 & 54.9 & 81.7 & +26.8 \\
    \grp{D}{D6} & Family richness & 331 & 44.8 & 93.3 & +48.5 \\
    \grp{D}{D7} & Read dominance & 484 & 93.7 & 100.0 & +6.3 \\
    \grp{D}{D8} & Low-read taxa & 381 & 29.9 & 83.2 & +53.3 \\
    \grp{D}{D9} & Dominance class & 291 & 84.1 & 99.0 & +14.9 \\
    \multicolumn{2}{@{}l}{\textbf{D} Diversity} & 2{,}482 & \textbf{66.6} & \textbf{94.1} & \textbf{+27.5} \\
    \addlinespace[3pt]
    \grp{E}{E1} & Connectivity & 357 & 77.0 & 100.0 & +23.0 \\
    \grp{E}{E2} & Reach type & 210 & 61.9 & 100.0 & +38.1 \\
    \multicolumn{2}{@{}l}{\textbf{E} River network} & 567 & \textbf{71.4} & \textbf{100.0} & \textbf{+28.6} \\
    \addlinespace[3pt]
    \grp{F}{F1} & Non-native fish & 218 & 82.3 & 98.6 & +16.3 \\
    \grp{F}{F3} & Marine strays & 49 & 82.5 & 77.5 & $-$5.0 \\
    \grp{F}{F4} & Major carps & 426 & 85.0 & 100.0 & +15.0 \\
    \grp{F}{F5} & Large-bodied & 256 & 78.0 & 99.6 & +21.6 \\
    \grp{F}{F6} & Sea-route fish & 38 & 65.8 & 97.4 & +31.6 \\
    \multicolumn{2}{@{}l}{\textbf{F} Species knowledge} & 987 & \textbf{81.5} & \textbf{98.4} & \textbf{+16.9} \\
    \midrule
    \multicolumn{2}{@{}l}{\textbf{All}} & 7{,}523 & \textbf{62.1} & \textbf{90.9} & \textbf{+28.8} \\
    \bottomrule
  \end{tabular}
  \caption{Accuracy (\%) of the zero-shot Qwen3.5-9B and of the same model after \method training on the 7{,}523 test questions, by family. Bold rows are group and overall accuracies weighted by the number of questions $n$. $^{\dagger}$C1 is withheld from all \method training.}
  \label{tab:supp-zeroshot}
\end{table*}

\Cref{tab:supp-zeroshot} gives the per-family accuracy of the backbone before and after training.
Accuracy rises in every task group, by 16.9 to 43.7 points.
The largest gains are on families that count or filter species under a stated rule: 62.9 points on dominant guild (B1), 57.0 on dam and migrants (C2) and 53.3 on low-read taxa (D8).
The withheld family C1 rises from 43.2\% to 64.8\% without a single C1 record in training, and Imagery rises from 53.4\% to 72.3\% with the vision pathway frozen.
River network moves from 71.4\% to 100.0\%.

\subsection{Adapters on the vision pathway}
\label{sec:supp-vision}

\begin{table*}[tp]
  \centering
  \small
  \setlength{\tabcolsep}{5pt}
  \begin{tabular}{@{}lcccccc@{}}
    \toprule
     & & & \multicolumn{2}{c}{Silent image replacement} & Announced image & \\
    \cmidrule(lr){4-5}
    Adapters & Imagery & C1 & Inv. & Flip & replacement & All questions \\
    \midrule
    Language model (\method) & 72.3 & 64.8 & 69.4 & 81.6 & 68.4 & 90.9 \\
    Language model + vision merger & \textbf{74.5} & \textbf{66.0} & \textbf{71.0} & \textbf{83.0} & \textbf{70.0} & \textbf{91.3} \\
    \bottomrule
  \end{tabular}
  \caption{Adapters on the vision merger in addition to the language model (\texttt{lora\_merger: true}, other settings as in \cref{tab:supp-hparams}). Accuracy (\%) on Imagery questions, on the withheld family C1 and on all test questions; invariance rate and flip accuracy on silent image replacements; answer accuracy on announced image replacements.}
  \label{tab:supp-merger}

  \vspace{12pt}
  \centering
  \small
  \setlength{\tabcolsep}{6pt}
  \begin{tabular}{@{}llccc@{}}
    \toprule
     & Family & Zero-shot & Withheld from training & Trained on the family \\
    \midrule
    \grp{C}{C1} & Scene \& fish & 43.2 & \textbf{64.8} & -- \\
    \grp{B}{B1} & Dominant guild & 35.1 & \textbf{74.8} & 98.0 \\
    \grp{D}{D8} & Low-read taxa & 29.9 & \textbf{60.9} & 83.2 \\
    \grp{E}{E2} & Reach type & 61.9 & \textbf{84.8} & 100.0 \\
    \bottomrule
  \end{tabular}
  \caption{Family hold-outs: accuracy (\%) on the original test questions of a family for the zero-shot backbone, for an adapter trained with that family withheld, and for the main run. C1 is withheld in the main run and in all three additional runs.}
  \label{tab:supp-holdout}

  \vspace{12pt}
  \centering
  \small
  \setlength{\tabcolsep}{6pt}
  \begin{tabular}{@{}lcccccc@{}}
    \toprule
     & \multicolumn{3}{c}{Edits} & Original & & \\
    \cmidrule(lr){2-4}
    Edited region of the patch & All & Preserving & Changing & questions & Acc. & Inv. \\
    \midrule
    River channel & 200 & 100 & 100 & 200 & 73 & 85 \\
    Riparian zone & 200 & 100 & 100 & 200 & 68 & 82 \\
    Remaining pixels of the patch & 200 & 100 & 100 & 200 & 78 & 91 \\
    \bottomrule
  \end{tabular}
  \caption{\method under silent region-level image edits. The evaluated system is the standard \method checkpoint with language-side adapters. Acc.\ is the percentage of edited instances answered correctly. Inv.\ is the percentage of reference-preserving edits for which the model selects the same option on the original and the edited image, among pairs with two parseable predictions.}
  \label{tab:supp-region}
\end{table*}

\Cref{tab:supp-merger} repeats the main run with adapters on the vision merger as well.
Every image-dependent measure rises: Imagery accuracy by 2.2 points to 74.5\%, the withheld family C1 to 66.0\%, and flip accuracy on silent image replacements to 83.0\%, with overall accuracy at 91.3\%.
The language-side adapters of the main run supply 18.9 of the 21.1 points gained on Imagery over the zero-shot backbone, and the merger adds the remaining 2.2.

\subsection{Family hold-outs}
\label{sec:supp-holdout}

\Cref{tab:supp-holdout} withholds one family in each of groups B, D and E from training, next to C1.
C1 is absent from the training data of the main run, which answers 64.8\% of the original C1 test questions.
For B1, D8 and E2 we train three separate adapters from the same pretrained Qwen3.5-9B checkpoint.
Each run excludes one designated family in addition to C1, with all original questions, silent edits and announced revisions derived from it.
The budget of 80{,}000 episodes and all other settings of \cref{tab:supp-hparams} are unchanged, and each adapter is evaluated on the original test questions of its designated family.
A family that never appears in training gains between 21.6 and 39.7 points over the zero-shot backbone: dominant guild (B1) rises from 35.1\% to 74.8\%, low-read taxa (D8) from 29.9\% to 60.9\%, reach type (E2) from 61.9\% to 84.8\%, and C1 from 43.2\% to 64.8\%.
Reading the evidence and applying a stated rule therefore transfer to rules outside the training families, and training on the family itself brings B1, D8 and E2 to 98.0\%, 83.2\% and 100.0\%.

\subsection{Region-level image edits}
\label{sec:supp-region}

\Cref{tab:supp-region} confines an image edit to one region of the patch.
Edits are built on the 10\,m grid of the original test patches.
Each patch is divided into three disjoint regions: the mapped river channel, the riparian zone of the benchmark without the channel pixels, and the remaining valid pixels of the patch.
An edit copies a contiguous area of a donor test patch at the same ground resolution into one region of the recipient patch.
The RGB bands and the source layers read by the question rule are copied over the same footprint, while the pixels outside the footprint, the question and the order of the answer options stay fixed.
The reference is recomputed from the edited source layers, and only edits with exactly one correct option are kept.
Every edited question is presented as a fresh query, without a notice of the edit.

For each region we build 200 valid edits, 100 that preserve the reference and 100 that change it, 600 edited instances in total, with at most one edit per original question in a region.
The edits are selected on the recomputed references before any model inference.
\method keeps its answer on 82\% to 91\% of reference-preserving edits and answers 68\% to 78\% of the edited instances.
Invariance is highest when the edit lies in the remaining pixels of the patch (91\%) and lowest in the riparian zone (82\%), so sensitivity concentrates on the channel and its banks, the regions the Imagery questions ask about.

\section{Formal definitions}
\label{sec:supp-formal}

This section states the quantities of \cref{sec:benchmark,sec:method} in full.

\subsection{Evidence, references and edits}

An evidence state $E$ is the finite set of witnesses shown with a question of family $t$.
The rule $f_t$ maps $E$ to a value, and the reference $y=f_t(E)$ is the option that carries this value, or ``none'' when no option does.
The support set $S(E)\subseteq E$ contains the witnesses the rule reads on $E$, and the load-bearing set $L(E)$ is given by \cref{eq:loadbearing}.
A witness the rule does not read cannot change its value, so
\begin{equation}
  L(E)\subseteq S(E)\subseteq E ,
\end{equation}
which holds in all 73{,}245 test records.
$L(E)$ is empty when the answer is over-determined, that is, when no single removal changes it.

An edit $T$ maps $E$ to $T(E)$ and may permute the options by $\sigma_T$, the identity for every edit except option permutations.
With $y'=f_t(T(E))$, the edit is \emph{answer-preserving} when $y'=y$, \emph{letter-changing only} when $\sigma_T$ is not the identity and $y'=\sigma_T(y)$, and \emph{answer-changing} otherwise.

\subsection{Metrics}

Let $\hat{o}(E)$, $\hat{S}(E)$ and $\hat{L}(E)$ be the option and the two sets of a model's reply on $E$, and let $\mathbf{1}[\cdot]$ be the indicator.
Each metric is a mean over the stated records:
\begin{align}
  \mathrm{Acc} &= \operatorname{mean}\ \mathbf{1}\bigl[\hat{o}(E)=y\bigr], \\
  \mathrm{Faith} &= \operatorname{mean}\ \mathbf{1}\bigl[\hat{o}(E)=y\ \wedge\ \hat{L}(E)=L(E)\bigr], \\
  \mathrm{Inv} &= \operatorname{mean}_{T\in\mathcal{P}}\ \mathbf{1}\bigl[\hat{o}(T(E))=\hat{o}(E)\bigr], \\
  \mathrm{Flip} &= \operatorname{mean}_{T\in\mathcal{C}}\ \mathbf{1}\bigl[\hat{o}(T(E))=y'\bigr], \\
  \mathrm{Perm} &= \operatorname{mean}_{\sigma}\ \mathbf{1}\bigl[\hat{o}(\sigma(E))=\sigma(\hat{o}(E))\bigr],
\end{align}
where $\mathcal{P}$ and $\mathcal{C}$ are the answer-preserving and the answer-changing silent edits.
Invariance compares the model with itself, and flip accuracy compares it with the recomputed reference.
Notice dependence is $\mathrm{Flip}$ on announced revisions minus $\mathrm{Flip}$ on silent edits.

Attribution faithfulness is measured on removal probes $(E,e)$ with $e\in E$.
The stated event $s=\mathbf{1}[e\in\hat{L}(E)]$ is read from the reply to the original question, and the measured event $m=\mathbf{1}[\hat{o}(E\setminus\{e\})\neq\hat{o}(E)]$ from the answer to the silently reduced evidence:
\begin{equation}
  \mathrm{AF}=\operatorname{mean}_{(E,e)}\ \mathbf{1}[s=m].
\end{equation}
For announced revisions, let $\hat{c}\in\{\text{yes},\text{no}\}$ be the changed line of the reply.
Inertia is the share of answer-changing revisions with $\hat{c}=\text{no}$, and redundancy over-reaction the share of edits to cited but redundant items with $\hat{c}=\text{yes}$.

\subsection{Reward}

For a parsed reply $a=(o,\hat{S},\hat{L})$, with changed line $\hat{c}$ for revisions, and reference $(y,S,L,c)$, \cref{eq:reward} reads
\begin{align}
  r(a)&=\frac{n(a)}{w_{\mathrm{ans}}+w_{\mathrm{lb}}+w_{\mathrm{sup}}+\delta\,w_{\mathrm{chg}}},\\
  n(a)&=w_{\mathrm{ans}}\,s_{\mathrm{ans}}+w_{\mathrm{lb}}\,\mathrm{F}_1(\hat{L},L)\notag\\
      &\quad+w_{\mathrm{sup}}\,\mathrm{F}_1(\hat{S},S)+\delta\,w_{\mathrm{chg}}\,\mathbf{1}[\hat{c}=c],
\end{align}
with $\delta=1$ for announced revisions and $\delta=0$ otherwise, so the denominator is 1 for questions and silent edits and 1.15 for revisions.
For two sets, $\mathrm{F}_1(\hat{X},X)=2|\hat{X}\cap X|/(|\hat{X}|+|X|)$, with $\mathrm{F}_1(\emptyset,\emptyset)=1$.
An unparsable reply receives $r=-0.2$, and every parsed reply has $r\in[0,1]$.

The answer score of \cref{eq:graded} uses the closeness $c_t(o,y)$ of the value $v_o$ of the chosen option to the reference value $v_y$.
With $d=|v_o-v_y|$ for counts and ordered classes,
\begin{equation}
  c_t(o,y)=
  \begin{cases}
    \max(0,\,1-d/3) & \text{counts, ordered classes},\\[2pt]
    |v_o\cap v_y|\,/\,|v_o\cup v_y| & \text{species sets},\\[2pt]
    \tfrac{1}{J}\sum_{j=1}^{J}c^{(j)} & \text{$J$ components},\\[2pt]
    0 & \text{otherwise},
  \end{cases}
\end{equation}
where a component $c^{(j)}$ is scored by the first line when it is a count and by equality otherwise.
When the reference is ``none'', the reply ``none'' scores $s_{\mathrm{ans}}=1$ and every option scores 0; when an option is correct, the reply ``none'' scores 0.

Two properties follow.
First, the reference reply attains $r=1$, the maximum.
Second, every question has exactly one correct option, so $c_t(o,y)<1$ for $o\neq y$ and hence $s_{\mathrm{ans}}<\rho$.
With the cited sets held fixed, the correct option therefore earns more than any other option by a margin above
\begin{equation}
  \frac{w_{\mathrm{ans}}(1-\rho)}{\sum_k w_k}=
  \begin{cases}
    0.30 & \text{questions and silent edits},\\
    0.26 & \text{announced revisions},
  \end{cases}
\end{equation}
which is the sense in which exactness always pays.

\subsection{Gradient estimator}

For one episode $x$, let $a_1,\dots,a_K$ be independent samples from $\pi_\theta(\cdot\mid x)$ with rewards $r_k$ and mean $\bar{r}$, and let $J(\theta)=\mathbb{E}_{a\sim\pi_\theta(\cdot\mid x)}[r(a)]$.
Merging identical replies leaves the sum of the sampled terms unchanged:
\begin{equation}
  g=\sum_{c\in\mathcal{C}}A_{c}\,\nabla_\theta\log\pi_\theta(c\mid x)=\frac{1}{K}\sum_{k=1}^{K}(r_k-\bar{r})\,\nabla_\theta\log\pi_\theta(a_k\mid x).
\end{equation}
Writing $\bar{r}_{-k}$ for the mean reward of the other $K-1$ samples gives $r_k-\bar{r}=\tfrac{K-1}{K}(r_k-\bar{r}_{-k})$.
Since $\bar{r}_{-k}$ is independent of $a_k$ and $\mathbb{E}[\nabla_\theta\log\pi_\theta(a_k\mid x)]=0$,
\begin{equation}
  \mathbb{E}[g]=\frac{K-1}{K}\,\nabla_\theta J(\theta).
\end{equation}
The group-relative advantage is thus a policy-gradient estimator with a leave-one-out baseline, scaled by the constant $3/4$ for $K=4$, which the learning rate absorbs.
When all $K$ samples earn the same reward, every $A_c$ is zero and the episode contributes no gradient.

\Cref{eq:loss} applies this estimator per token: the log-probability of each candidate is divided by its length $|c|$, so that a long reply does not weigh more than a short one.
The reference reply $a^{*}$ has $r(a^{*})=1$ and enters with probability $q=0.5$ and weight $1-\bar{r}\geq0$.
It is a demonstration term on the log-likelihood of $a^{*}$ whose weight is the gap between the reference and the current sampled mean, and it vanishes once the samples reach full reward.
When the token budget of a gradient step binds, the candidates with the smallest $|A_c|$ are dropped.

\subsection{Supervised consistency term}

In \cref{eq:cf}, $p_E$ is the distribution over the answer options at the answer position of the reply, and
\begin{equation}
  \mathrm{KL}_{\mathrm{sym}}(p,q)=\tfrac{1}{2}\bigl[\mathrm{KL}(p\,\|\,q)+\mathrm{KL}(q\,\|\,p)\bigr].
\end{equation}
The first case of \cref{eq:cf} covers answer-preserving edits and option permutations, and the second case answer-changing edits: it pushes the log-probability of the old answer $y$ on the edited evidence at least a margin $m=1$ below its value on the original evidence, which is treated as a constant.

\end{document}